\documentclass[11pt]{article}
\usepackage[preprint]{acl}
\usepackage{times}
\usepackage{latexsym}
\usepackage[T1]{fontenc}
\usepackage[utf8]{inputenc}
\usepackage{microtype}
\usepackage{graphicx}
\usepackage{amsmath,amssymb}
\usepackage{booktabs,array,calc}

\usepackage{multirow}

\newtheorem{proposition}{Proposition}

\usepackage{amsmath,amssymb,amsthm}

\title{Trace Bilevel Skills: Learning Reusable Agent Skills from Execution Traces}
\author{ QingChang Ma\textsuperscript{1},
    Hui Ma\textsuperscript{1*},
    Fei Xing\textsuperscript{2},
    Yang Xu\textsuperscript{1},
    Yang Jiao\textsuperscript{3}\\
  \textsuperscript{1}Xinjiang Key Laboratory of Intelligent Computing and Smart Applications,\\ School of Software, Xinjiang University, China \\
  \textsuperscript{2}College of Geography and Remote Sensing Sciences, Xinjiang University, China \\
  \textsuperscript{3}School of Computer Science and Engineering, Southeast University, China\\
  \texttt{mackm@stu.xju.edu.cn},  \texttt{huima@xju.edu.cn}
  }

\begin{document}
\maketitle
\begin{abstract}
Large Language Model (LLM) agents are increasingly deployed in long-horizon tasks, yet static parametric knowledge limits their adaptability. Distilling reusable skills from execution traces is promising, but existing methods rely on local heuristics that poorly reflect downstream utility and decouple trace retention from skill updating without provenance control, accumulating noisy, redundant, or conflicting knowledge. To address this, we propose Trace-guided Bilevel Skill Learning (TBS), an optimization-driven framework whose upper level retains high-value, non-redundant traces guided by deployment feedback, while its lower level determines skill additions, deletions, and revisions under evidence-support and edit-compatibility constraints. Exploiting the piecewise-affine lower-level structure, we recast TBS as a response-constrained single-level problem and develop a cutting-plane algorithm with region verification, cut maintenance, and theoretical guarantees. Across diverse benchmarks and LLM backbones, TBS consistently improves task performance with broad cross-model applicability and superior optimization efficiency.

\end{abstract}

\section{Introduction}\label{sec:introduction}\label{introduction}

Large language model (LLM) agents are widely deployed in long-horizon tasks involving tool use and complex reasoning~\cite{yao2023react}, where they iteratively invoke tools, incorporate environmental feedback, and adapt decisions to intermediate outcomes~\cite{wang2024awm}. Yet as task complexity grows, static parametric knowledge alone proves insufficient for evolving demands; accumulating and reusing execution experience is therefore essential for long-term adaptability~\cite{shinn2023reflexion}. Historical trajectories record operational processes, feedback, and decision adjustments, providing a foundation for extracting reusable reasoning strategies and procedural knowledge. However, raw trajectories often mix task-specific details, redundant operations, and experience of uneven transferability~\cite{zhou2026skillsurvey}. Effectively curating these trajectories and distilling valuable experience into reusable skills has thus become a central challenge for long-horizon agents.

\begin{figure}[!t]
\centering
\captionsetup{font=footnotesize}
\includegraphics[
  width=\columnwidth,
  trim=55 95 55 30,
  clip
]{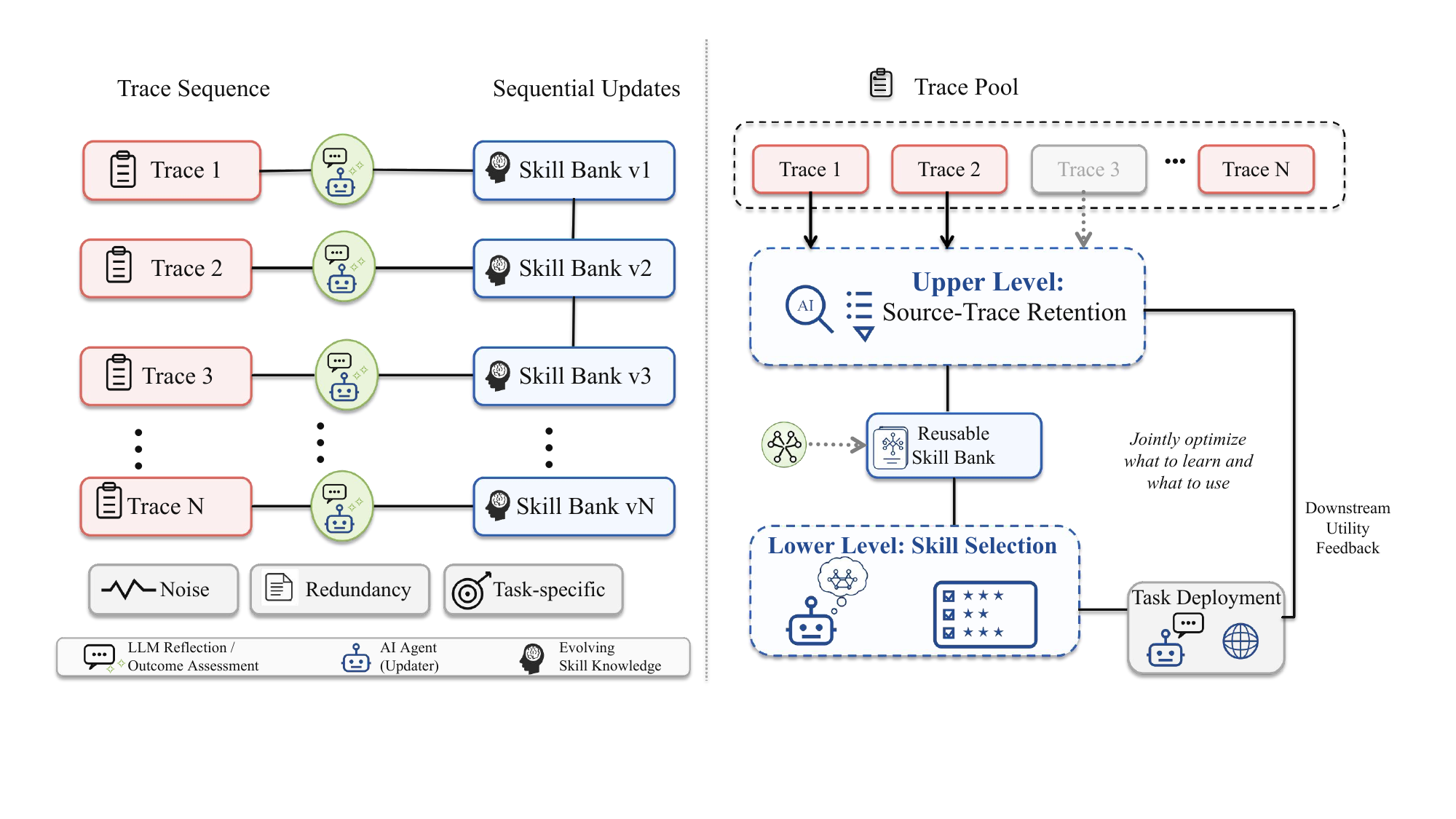}
\caption{Heuristic skill evolution vs.\ TBS. \textbf{Left:} local heuristics accumulate noisy, redundant knowledge. \textbf{Right:} TBS jointly optimizes trace retention and skill editing via feedback-driven bilevel optimization.}
\label{fig:tbs_intro}
\vspace{-10pt}
\end{figure}

Recent studies have explored the storage, extraction, and reuse of historical experience from several perspectives: (i) \textit{trajectory memory and experience management}, which leverage feedback and accumulated experience from previous interactions to improve subsequent agent behavior~\cite{zhao2024expel}; (ii) \textit{trajectory reflection and experience extraction}, which refine agent outputs through self-feedback and transform historical interactions into reusable strategies, workflows, and procedural knowledge through trajectory distillation and experience extraction~\cite{madaan2023selfrefine,zhao2024expel,ouyang2025reasoningbank}; and (iii) \textit{skill learning and continual evolution}, which acquire executable skills through environmental interaction, improve agent behavior through evolving contextual guidance and modular prompt optimization, and further explore skill-based memory operations and cross-trajectory experience integration~\cite{zhang2025ace,zhang2026memskill,ni2026trace2skill}. These studies have advanced agents' ability to organize historical experience, extract reusable knowledge, and continuously improve their skills for subsequent tasks.

Despite this progress, source-trajectory selection and retention still largely rely on heuristic signals, such as task success or failure, execution rewards, or individual reflection results, which provide limited evidence of the actual contribution of specific experiences to subsequent skill learning~\citep{he2026webstar}. Moreover, existing methods often treat trajectory selection and skill learning as separate processes, overlooking their mutual dependence: retained trajectories determine the evidence available for skill learning, while the downstream utility of learned skills reflects the actual value of their source trajectories~\citep{huang2026skilllens}. 

To address these issues, we introduce Trace-guided Bilevel Skill Learning (TBS), a framework that coordinates source-trace retention and skill editing via downstream deployment feedback through three key designs. First, we construct a provenance-aware candidate edit pool linking candidate skill edits to their source traces, evaluating trace value by the downstream utility of the updated skill bank. Second, we formulate trace retention and skill editing as a constrained bilevel optimization problem: the upper level aims to retain high-value, non-redundant traces to maximize task performance, while the lower level optimizes skill updates from the retained evidence. Third, we adopt a cutting-plane algorithm for efficient joint optimization with faster convergence, supported by theoretical convergence and complexity guarantees. Overall, TBS integrates seamlessly into mainstream agent frameworks, enabling sustained trace reuse and autonomous skill evolution.

Our main contributions are as follows:
\begin{itemize}[leftmargin=1.2em,itemsep=1pt,topsep=2pt,parsep=0pt,partopsep=0pt]
    \item We propose a new paradigm for agent skill learning, 
    namely TBS. Compared with existing methods that rely on 
    heuristic signals for source-trace selection, TBS leverages 
    downstream task feedback to identify high-value source 
    traces and exploits complementary information across 
    traces to jointly optimize skill updates, enabling agents 
    to learn more reusable skills.
    \item We formulate source-trace retention and skill learning 
    as a unified constrained bilevel optimization problem and 
    develop a cutting-plane algorithm to solve it. To the best 
    of our knowledge, this is the first work to jointly optimize 
    source-trace retention and skill learning for LLM agents 
    through constrained bilevel optimization and to provide 
    a theoretical complexity guarantee.
    \item We conduct extensive experiments across diverse task benchmarks and execution models. Our results demonstrate that TBS improves agent task performance and offers broad applicability across models and efficient optimization.
\end{itemize}

\section{Related Work}\label{sec:related-work}\label{related-work}

\subsection{Agent Skills and Skill Evolution}
\label{sec:agent_skills}
Agent skills encapsulate recurring workflows and operational knowledge
into reusable guidance for long-horizon tasks.
Following the skill lifecycle taxonomy of acquisition, retrieval, and
evolution~\cite{zhou2026skillsurvey}, prior work first induces
executable procedures and actionable guidelines from environmental
interaction and historical
trajectories~\cite{wang2023voyager,zhao2024expel,wang2024awm,ni2026trace2skill}.
As skill libraries scale, subsequent studies organize, index, and
compose modular skills to enable targeted reuse across complex
tasks~\cite{ouyang2025reasoningbank,wang2026skillx}.
To further maintain skill quality over time, recent efforts iteratively
refine skill banks via reflective context updates, contrastive
trajectory analysis, or reinforcement
learning~\cite{zhang2025ace,hao2026recreate,xia2026skillrl,chen2026skillcat}.
However, existing approaches rely largely on local heuristics, isolated
reflection, or decoupled sequential updates; in contrast, we adopt an
optimization-based approach to coordinate experience retention and skill
updating.

\subsection{Bilevel Optimization}
\label{sec:bilevel_optimization}
Bilevel optimization spans hyperparameter tuning, meta-learning, reinforcement learning, and architecture search~\cite{sinha2018review,liu2022investigating}, with three main solver lines. Hypergradient methods differentiate through lower-level responses~\cite{ji2021bilevel,hong2023two,grazzi2026bilevellearning,wu2026bilevel}, requiring differentiable objectives and costly Hessians unsuitable for black-box LLMs. Value-function methods enable Hessian-free, first-order updates via relaxed lower-level optimality~\cite{kwon2023fully,shen2023penalty,yao2024constrained,benchouk2026relaxation}, yet still require repeated lower-level solves under coupled constraints. Cutting-plane methods exclude suboptimal responses via polyhedral outer approximations~\cite{kelley1960cutting,fischetti2017new}, extending to distributed bilevel optimization and black-box LLM tuning~\cite{jiao2023asynchronous,jiao2024provably,ma2026asyndbt}. Following this line, we cast trace retention and skill learning as a bilevel problem, exploiting its piecewise-affine lower level via maintained cutting planes for efficient feedback-driven optimization.

\section{Method}
\label{sec:method}
In this section, we first present the bilevel formulation of TBS (Section~\ref{sec:tbs_formulation}), then detail the cutting-plane algorithm based on a single-level reformulation (Section~\ref{sec:regional_cutting_plane}) and the skill bank update and task-specific retrieval mechanisms (Section~\ref{sec:skill_deployment}), and finally analyze the computational complexity of TBS (Section~\ref{sec:complexity}).

\subsection{TBS Bilevel Optimization Problem}
\label{sec:tbs_formulation}

\noindent\textit{Notation.}
Given a frozen language agent $\mathcal A$ and $N$ development execution traces $\mathcal T=\{\tau_j\}_{j=1}^N$, a reflection model first constructs an initial skill bank $\mathcal B_0$~\cite{wang2024awm} and then proposes a fixed set of $L$ candidate edits $\mathcal E=\{e_\ell\}_{\ell=1}^L$ covering skill additions, deletions, and revisions~\cite{zhao2024expel}.
We represent the retained source traces (under a retention budget $m$) and the applied skill edits by binary vectors $\mathbf b\in\{0,1\}^N$ and $\mathbf u\in\{0,1\}^L$, respectively, yielding the updated skill bank $\mathcal B(\mathbf u)$.
Evaluating $\mathcal A$ on $M$ development tasks with a fixed top-$k$ retrieval rule produces the average task utility $F(\mathcal B)$ and the editing utility gain $F(\mathcal B(\mathbf u))-F(\mathcal B_0)$ (see Appendix~\ref{app:notation-setup}).

Existing trace-based skill learning approaches face two challenges:
(i)~the downstream utility of source traces is difficult to assess, as local heuristic signals fail to reflect their true contribution to subsequent skills; and
(ii)~skill consolidation lacks dependency control and conflict resolution, making decoupled updates prone to overlap and conflict during cross-trace evolution.
To address these challenges, we propose TBS to improve agent performance on subsequent tasks by selecting high-value, non-redundant source traces and coordinating skill bank updates under evidence-supported compatibility constraints.
This design overcomes the limitations of trace-value evaluation and decoupled updating, enabling more effective trace selection and enhancing the utility of learned skills.
We formulate this process as the following bilevel optimization problem:
\begingroup
\setlength{\abovedisplayskip}{5pt}
\setlength{\belowdisplayskip}{5pt}
\setlength{\abovedisplayshortskip}{3pt}
\setlength{\belowdisplayshortskip}{3pt}
\setlength{\jot}{0pt}
\begin{equation}
\label{eq:discrete_bilevel}
\begin{aligned}
\min_{\mathbf b}\;&
 F(\mathcal B_0)
 -F\bigl(\mathcal B(\mathbf u^\star(\mathbf b))\bigr)
 +\lambda_{\mathrm{red}}\mathbf b^\top K_\tau\mathbf b
\\
\mathrm{s.t.}\;&
 \mathbf u^\star(\mathbf b)\in
 \operatorname*{arg\,min}_{\mathbf v\in\mathcal V_d(\mathbf b)}
 \bigl[
 -\mathbf b^\top W\mathbf v
 +\tfrac{\beta}{2}\mathbf 1^\top\mathbf v
 \bigr],
\\
\mathrm{var.}\;&
 \mathbf b\in\{0,1\}^{N},
 \quad \mathbf 1^\top\mathbf b=m.
\end{aligned}
\end{equation}
\endgroup
where $\mathcal V_d(\mathbf b)=\{\mathbf v\in\{0,1\}^L : \mathbf H\mathbf v\le\mathbf C\mathbf b,\ \mathbf G\mathbf v\le\mathbf 1\}$ is the feasible edit set induced by $\mathbf b$, enforcing evidence support ($\mathbf H\mathbf v\le\mathbf C\mathbf b$) and edit compatibility ($\mathbf G\mathbf v\le\mathbf 1$), with $\mathbf 1$ denoting an all-ones vector.
Here, $\mathbf W\in\mathbb R^{N\times L}$ and $\mathbf K_\tau\in\mathbb R^{N\times N}$ encode trace-to-edit support and pairwise trace similarity, $\beta>0$ and $\lambda_{\mathrm{red}}\ge 0$ weight the editing cost and redundancy penalty, and ties in $\mathbf u^*(\mathbf b)$ are broken deterministically.
In short, the lower level determines optimal, feasible edits for the retained traces, while the upper level ensures high-value, non-redundant trace selection to maximize downstream skill utility.

\noindent\textbf{Challenges in optimizing Eq.~\eqref{eq:discrete_bilevel}.}
We seek an optimization-driven solution to joint trace retention and
skill editing. Two challenges arise. First, both decisions are binary.
Changing the retained traces affects both the edit support scores
\(W^\top b\) and the feasible edit set \(\mathcal{V}_{\mathrm d}(b)\).
Comparing trace subsets therefore requires repeatedly solving the
lower-level binary optimization problem. Second, the upper-level
objective depends on the agent's performance on development tasks.
The discrete editing and retrieval steps make it difficult to
differentiate the task score with respect to the decision variables.

To address these challenges, we make three changes to
Eq.~\eqref{eq:discrete_bilevel}. First, inspired by continuous sample
weighting in bilevel coreset selection~\citep{hao2023bilevelcoreset},
we introduce continuous trace weights \(p\) and a continuous edit
state \(z\). We retain the trace budget and edit compatibility
constraints and extend the evidence constraint to \(Hv\leq Cp\).
Second, drawing on constrained quadratic programming in
OptNet~\citep{amos2017optnet}, we replace the linear edit cost
\(\tfrac{\beta}{2}\mathbf{1}^\top v\) with the squared-norm cost
\(\tfrac{\beta}{2}\lVert v\rVert_2^2\). The two costs agree at binary
points, and the quadratic cost makes the continuous lower-level
problem strongly convex, yielding a unique response for each \(p\).
Finally, following task-based evaluation of language model
pipelines~\citep{khattab2024dspy}, we evaluate the updated skill bank
using Eq.~\eqref{eq:discrete_bilevel}. To obtain an executable bank,
we first recover the retained traces from \(p\), then map \(z\) to
a binary edit plan that satisfies the evidence constraints induced
by those traces. These changes yield the following continuous
bilevel problem.
\begingroup
\setlength{\abovedisplayskip}{5pt}
\setlength{\belowdisplayskip}{5pt}
\setlength{\abovedisplayshortskip}{3pt}
\setlength{\belowdisplayshortskip}{3pt}
\setlength{\jot}{0pt}
\begin{equation}
\begin{aligned}
\inf_{\mathbf p,\mathbf z}\;&
 F(\mathcal B_0)
 -F\bigl(\mathcal B(\widehat{\mathbf u})\bigr)
 +\lambda_{\mathrm{red}}\mathbf p^\top K_\tau\mathbf p
\\
\mathrm{s.t.}\;&
 \mathbf z=
 \operatorname*{arg\,min}_{\mathbf v\in\mathcal V_c(\mathbf p)}
 \bigl[
 -\mathbf p^\top W\mathbf v
 +\tfrac{\beta}{2}\lVert\mathbf v\rVert_2^2
 \bigr],
\\
\mathrm{var.}\;&
 \mathbf p\in[0,1]^N,
 \quad \mathbf1^\top\mathbf p=m.
\end{aligned}
\label{eq:continuous_bilevel}
\end{equation}
\endgroup
In Eq.~\eqref{eq:continuous_bilevel}, given trace weights $\mathbf p\in\mathcal P=\{\mathbf p\in[0,1]^N : \mathbf 1^\top\mathbf p=m\}$, the lower level determines the optimal edit state $\mathbf z$ over $\mathcal V_c(\mathbf p)=\{\mathbf v\in[0,1]^L : \mathbf H\mathbf v\le\mathbf C\mathbf p,\ \mathbf G\mathbf v\le\mathbf 1\}$.
Here, $-\mathbf p^\top\mathbf W\mathbf v$ favors edits supported by high-weight traces, while $\frac{\beta}{2}\|\mathbf v\|_2^2$ regularizes editing cost.
When $\mathbf C$ is elementwise nonnegative and $\beta>0$, $\mathcal V_c(\mathbf p)$ is nonempty and the objective is strongly convex, guaranteeing a unique optimal response $\mathbf z$.
The upper level selects source traces to retain via two terms.
The first term, $F(\mathcal B_0)-F(\mathcal B(\hat{\mathbf u}))$, measures the negative utility gain on development tasks: we retain the top-$m$ weighted traces, project $\mathbf z$ to the nearest feasible binary edit plan $\hat{\mathbf u}$ in Euclidean distance, and evaluate the resulting skill bank.
The second term, $\lambda_{\mathrm{red}}\mathbf p^\top\mathbf K_\tau\mathbf p$, penalizes trace redundancy via $\mathbf K_\tau$ with weight $\lambda_{\mathrm{red}}$.

\begin{figure*}[t]
    \centering
    \includegraphics[width=\textwidth]{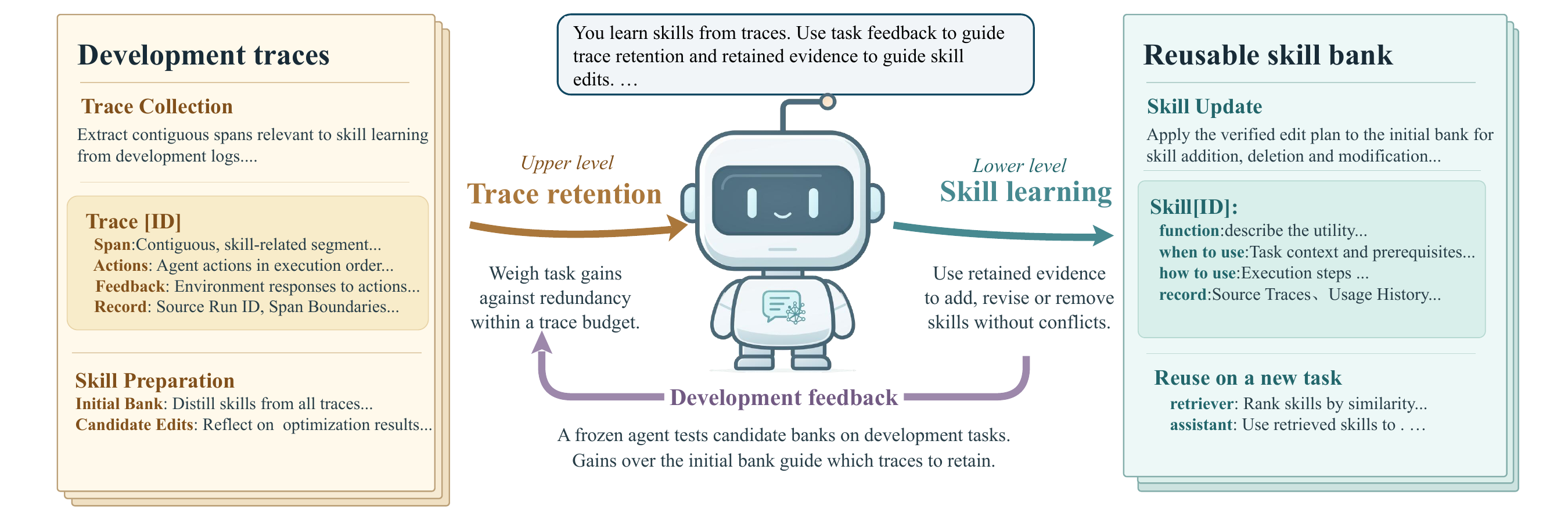}
    \caption{Overview of the TBS framework. TBS adopts an optimization-based approach that formulates source-trace retention and skill bank updating as a bilevel optimization problem via downstream feedback. By balancing task gains against redundancy and performing conflict-free, evidence-grounded edits, it builds a high-utility skill bank.}
    \label{fig:tbs_framework}
    \vspace{-10pt}
\end{figure*}

\subsection{Cutting Plane Algorithm}
\label{sec:regional_cutting_plane}

In Eq.~\eqref{eq:continuous_bilevel}, the trace weights affect both the lower-level editing objective and the evidence constraints, so direct nested search requires repeated lower-level solves.
Moreover, the upper-level utility depends on actual task execution and is difficult to differentiate directly.
Following prior work~\cite{jiao2023asynchronous,jiao2024provably,ma2026asyndbt}, we adopt a cutting-plane method with response checks.
We express lower-level optimality as a tolerance constraint, reuse affine responses within verified regions, and progressively exclude violating candidates using linear cuts.
This reduces repeated solves and controls computational cost while retaining skill-bank evaluation based on actual task feedback.

\noindent\textit{Single Level Reformulation.}
In Eq.~\eqref{eq:continuous_bilevel}, the trace weights $\mathbf p$ affect both the lower-level editing objective and the evidence constraints. Direct nested optimization therefore requires repeated lower-level solves. Following response-constraint reformulation and approximate bilevel optimization~\cite{jiao2026fpll,ji2021bilevel}, we denote the unique lower-level optimal response by $\mathbf z^*(\mathbf p)$ and define the response distance as $h(\mathbf p,\mathbf z)=\frac{1}{2}\|\mathbf z-\mathbf z^*(\mathbf p)\|_2^2$. Lower-level optimality is then equivalent to $h(\mathbf p,\mathbf z)=0$.
To allow a controlled deviation from the optimal response during iteration, we introduce a nonnegative tolerance $\varepsilon$ and define the joint variable $\mathbf w=(\mathbf p^\top,\mathbf z^\top)^\top$. This yields the following relaxed single-level problem:
\begingroup
\setlength{\abovedisplayskip}{5pt}
\setlength{\belowdisplayskip}{5pt}
\setlength{\abovedisplayshortskip}{3pt}
\setlength{\belowdisplayshortskip}{3pt}
\setlength{\jot}{0pt}
\begin{equation}
\begin{aligned}
\inf\;&
 F(\mathcal B_0)-F(\mathcal B(\hat{\mathbf u}))
 +\lambda_{\mathrm{red}}\mathbf p^\top\mathbf K_\tau\mathbf p,
\\
\mathrm{s.t.}\;&
 h(\mathbf p,\mathbf z)\leq\varepsilon,
\\
\mathrm{var.}\;&
 \mathbf p,\,\mathbf z.
\end{aligned}
\label{eq:single_level_reformulation}
\end{equation}
\endgroup
Here, the objective, recovery rule, and constraints $\mathbf p\in\mathcal P$, $\mathbf z\in\mathcal V_c(\mathbf p)$ follow Eq.~\eqref{eq:continuous_bilevel}, and $\varepsilon=0$ recovers the lower-level optimality condition.

To avoid repeated lower-level solves during response checks, we exploit the strongly convex multiparametric quadratic programming (mp-QP) structure of Eq.~\eqref{eq:continuous_bilevel}. Collecting the evidence, compatibility, and box constraints into $\mathbf A\mathbf z\leq\mathbf d(\mathbf p)$, mp-QP theory~\cite{arnstrom2024high} implies that for a fixed active constraint set $\mathcal I$, the optimal response $\mathbf z^*(\mathbf p)$ is affine over its polyhedral validity region $\mathcal R_{\mathcal I}$:
\begingroup
\setlength{\abovedisplayskip}{5pt}
\setlength{\belowdisplayskip}{5pt}
\setlength{\abovedisplayshortskip}{3pt}
\setlength{\belowdisplayshortskip}{3pt}
\setlength{\jot}{0pt}
\thickmuskip=2mu
\begin{equation}
\begin{aligned}
&\mathbf z^*(\mathbf p)
 =\mathbf z_{\mathcal I}(\mathbf p)
 =\mathbf M_{\mathcal I}\mathbf p+\mathbf q_{\mathcal I},
 \quad\mathbf p\in\mathcal R_{\mathcal I},
\\
&\mathcal R_{\mathcal I}
 =\{\mathbf p\in\mathcal P\mid
 \mathbf A\mathbf z_{\mathcal I}(\mathbf p)
 \leq\mathbf d(\mathbf p),
 \boldsymbol\mu_{\mathcal I}(\mathbf p)
 \geq\mathbf 0\},
\end{aligned}
\label{eq:affine_response}
\end{equation}
\endgroup
where the affine parameters $(\mathbf M_{\mathcal I},\mathbf q_{\mathcal I})$ and active multipliers $\boldsymbol\mu_{\mathcal I}(\mathbf p)$ are determined by the KKT conditions under active set $\mathcal I$ (see Appendix~\ref{app:param-computation} for closed-form expressions).Thus, verifying whether the current response can be reused reduces to checking linear inequalities in $\mathbf p$ (primal feasibility and dual nonnegativity), with the active set recomputed only when $\mathbf p$ leaves $\mathcal R_{\mathcal I}$. Within $\mathcal R_{\mathcal I}$, the response distance simplifies to the convex quadratic function $h_{\mathcal I}(\mathbf w)=\frac{1}{2}\|\mathbf z-\mathbf M_{\mathcal I}\mathbf p-\mathbf q_{\mathcal I}\|_2^2$, enabling local linear cutting-plane outer approximations in the next step.

\noindent\textit{Cutting Plane Optimization with Response Checks.}
For the current validity region, let $\Omega_{\mathcal I}=\{\mathbf w\in\Omega\mid \mathbf p\in\mathcal R_{\mathcal I}\}$, where $\Omega=\{\mathbf w\mid \mathbf p\in\mathcal P,\ \mathbf z\in\mathcal V_c(\mathbf p)\}$ collects the trace budget and editing constraints. Since $h_{\mathcal I}(\mathbf w)$ is convex quadratic over $\Omega_{\mathcal I}$, its sublevel set defining the tolerance-feasible region is convex~\cite{bubeck2015convex}:
\begingroup
\setlength{\abovedisplayskip}{5pt}
\setlength{\belowdisplayskip}{5pt}
\setlength{\abovedisplayshortskip}{3pt}
\setlength{\belowdisplayshortskip}{3pt}
\begin{equation}
\mathcal Z_{\mathcal I}^{\mathrm{relax}}
=\{\mathbf w\in\Omega_{\mathcal I}\mid
h_{\mathcal I}(\mathbf w)\leq\varepsilon\}.
\label{eq:relax_feasible_set}
\end{equation}
\endgroup
To solve the resulting master problem tractably, we construct a polyhedral outer approximation of $\mathcal Z_{\mathcal I}^{\mathrm{relax}}$ using finitely many linear cuts~\cite{jiao2024provably}. Denoting the $j$-th cut by $l_j(\mathbf w)=\mathbf a_j^\top\mathbf p+\mathbf b_j^\top\mathbf z+c_j$ with coefficient vectors $\mathbf a_j,\mathbf b_j$ and scalar $c_j$, the approximate feasible set at iteration $t$ is
\begingroup
\setlength{\abovedisplayskip}{5pt}
\setlength{\belowdisplayskip}{5pt}
\setlength{\abovedisplayshortskip}{3pt}
\setlength{\belowdisplayshortskip}{3pt}
\begin{equation}
\mathcal Q_{\mathcal I}^t
=\{\mathbf w\in\Omega_{\mathcal I}\mid
l_j(\mathbf w)\leq 0,\,j\in\mathcal A^t\},
\label{eq:outer_approx}
\end{equation}
\endgroup
where $\mathcal A^t$ indexes the cuts retained in the current region. Because $\mathcal Z_{\mathcal I}^{\mathrm{relax}}\subseteq\mathcal Q_{\mathcal I}^t$, each iteration minimizes the upper-level objective over $\mathcal Q_{\mathcal I}^t$. We collect the nonnegative multipliers $\lambda_j$ in
$\boldsymbol\lambda$ and sum over the retained cuts
$j\in\mathcal A^t$ to obtain the partial Lagrangian
\begingroup
\setlength{\abovedisplayskip}{5pt}
\setlength{\belowdisplayskip}{5pt}
\setlength{\abovedisplayshortskip}{3pt}
\setlength{\belowdisplayshortskip}{3pt}
\setlength{\jot}{0pt}
\begin{equation}
\begin{aligned}
&\mathcal L_{\mathcal I}(\mathbf p,\mathbf z,\boldsymbol\lambda)
 = F(\mathcal B_0)-F(\mathcal B(\hat{\mathbf u}))\\
&\quad {}+\lambda_{\mathrm{red}}\mathbf p^\top\mathbf K_\tau\mathbf p
 +{\textstyle\sum_j}\lambda_j l_j(\mathbf w).
\end{aligned}
\label{eq:partial_lagrangian}
\end{equation}
\endgroup
The cut terms contribute gradients $\sum_{j\in\mathcal A^t}\lambda_j\mathbf a_j$ and $\sum_{j\in\mathcal A^t}\lambda_j\mathbf b_j$ with respect to $\mathbf p$ and $\mathbf z$, respectively. Because the task utility $F(\mathcal B(\hat{\mathbf u}))$ depends on black-box LLM execution and discrete edit recovery, its exact gradient with respect to $(\mathbf p,\mathbf z)$ is unavailable. Instead, we obtain feedback-driven gradient estimates of the negative utility gain via a score-function (log-derivative) estimator over candidate trace and edit configurations induced by $(\mathbf p,\mathbf z)$ using development-set task evaluations~\cite{ma2026asyndbt}. Combining the $\mathbf p$-block estimate with the analytical gradient $2\lambda_{\mathrm{red}}\mathbf K_\tau\mathbf p$ of the symmetric redundancy penalty yields the objective update directions $\mathbf g_p^t$ and $\mathbf g_z^t$. Integrating these directions with the cut gradients, we sequentially update the two variable blocks and dual multipliers~\cite{jiao2026fdro}:
\begingroup
\setlength{\abovedisplayskip}{5pt}
\setlength{\belowdisplayskip}{5pt}
\setlength{\abovedisplayshortskip}{3pt}
\setlength{\belowdisplayshortskip}{3pt}
\setlength{\jot}{0pt}
\medmuskip=2mu
\thickmuskip=3mu
\begin{equation}
\begin{aligned}
\mathbf p^{t+1}
&=\Pi_{\Omega_{\mathcal I}^p(\mathbf z^t)}
\Bigl[\mathbf p^t-\eta_p
\bigl(\mathbf g_p^t+
{\textstyle\sum_j}\lambda_j^t\mathbf a_j\bigr)\Bigr],
\\
\mathbf z^{t+1}
&=\Pi_{\Omega_{\mathcal I}^z(\mathbf p^{t+1})}
\Bigl[\mathbf z^t-\eta_z
\bigl(\mathbf g_z^t+
{\textstyle\sum_j}\lambda_j^t\mathbf b_j\bigr)\Bigr],
\\
\tilde{\lambda}_j^{t+1}
&=\bigl[\lambda_j^t+\eta_\lambda
l_j(\mathbf w^{t+1})\bigr]_+,
\quad j\in\mathcal A^t,
\end{aligned}
\label{eq:primal_dual_update}
\end{equation}
\endgroup
where both sums run over $j\in\mathcal A^t$,
$\eta_p,\eta_z,\eta_\lambda>0$ are step sizes,
and $[x]_+=\max\{x,0\}$. The projection sets $\Omega_{\mathcal I}^p(\mathbf z^t)$ and $\Omega_{\mathcal I}^z(\mathbf p^{t+1})$ restrict $\mathbf p$ and $\mathbf z$ to their feasible slices with the complementary block fixed; $\mathbf g_p^t$ and $\mathbf g_z^t$ are evaluated at $(\mathbf p^t,\mathbf z^t)$ and $(\mathbf p^{t+1},\mathbf z^t)$, respectively; and $\tilde{\lambda}_j^{t+1}$ denotes the updated multiplier prior to cut-set maintenance.
After generating each candidate $\mathbf w^{t+1}$, we evaluate $h_{\mathcal I}(\mathbf w^{t+1})$ and record candidates passing the response check along with their actual task objectives. During the first $T_1$ iterations, cut-set maintenance is triggered every $k_{\mathrm{pre}}$ iterations, where $T_1$ and $k_{\mathrm{pre}}$ denote the maintenance horizon and interval, respectively.

\noindent\textit{Adding a New Cut.}
Given $\mathbf p^{t+1}\in\mathcal R_{\mathcal I}$, if $h_{\mathcal I}(\mathbf w^{t+1})\leq\varepsilon$, the candidate already satisfies the response tolerance and no new cut is needed. Otherwise, $h_{\mathcal I}(\mathbf w^{t+1})>\varepsilon$, and we construct a linear cutting plane $l_{j_{\mathrm{new}}}(\mathbf w)\leq 0$ (indexed by $j_{\mathrm{new}}$) to separate $\mathbf w^{t+1}$ from the tolerance-feasible set $\mathcal Z_{\mathcal I}^{\mathrm{relax}}$~\cite{jiao2023asynchronous}. Specifically, a valid cut must retain all feasible points in the current region while strictly excluding the violating iterate:
\begingroup
\setlength{\abovedisplayskip}{5pt}
\setlength{\belowdisplayskip}{5pt}
\setlength{\abovedisplayshortskip}{3pt}
\setlength{\belowdisplayshortskip}{3pt}
\setlength{\jot}{0pt}
\begin{equation}
\left\{
\begin{aligned}
&l_{j_{\mathrm{new}}}(\mathbf w)\leq 0,\quad
\forall\,\mathbf w\in\mathcal Z_{\mathcal I}^{\mathrm{relax}},\\
&l_{j_{\mathrm{new}}}(\mathbf w^{t+1})>0.
\end{aligned}
\right.
\label{eq:cut_conditions}
\end{equation}
\endgroup
Because $h_{\mathcal I}$ is convex quadratic over $\Omega_{\mathcal I}$, its first-order Taylor expansion at $\mathbf w^{t+1}$ forms a global lower bound on $h_{\mathcal I}(\mathbf w)$ throughout the region~\cite{bubeck2015convex}, i.e., $h_{\mathcal I}(\mathbf w^{t+1})+\nabla h_{\mathcal I}(\mathbf w^{t+1})^\top(\mathbf w-\mathbf w^{t+1})\leq h_{\mathcal I}(\mathbf w)$. We therefore define the new cut function as
\begingroup
\setlength{\abovedisplayskip}{5pt}
\setlength{\belowdisplayskip}{5pt}
\setlength{\abovedisplayshortskip}{3pt}
\setlength{\belowdisplayshortskip}{3pt}
\setlength{\jot}{0pt}
\begin{equation}
\begin{aligned}
l_{j_{\mathrm{new}}}(\mathbf w)
&:=h_{\mathcal I}(\mathbf w^{t+1})-\varepsilon\\
&\quad {}+\nabla h_{\mathcal I}(\mathbf w^{t+1})^\top
(\mathbf w-\mathbf w^{t+1}),
\end{aligned}
\label{eq:new_cut}
\end{equation}
\endgroup
and impose the linear constraint $l_{j_{\mathrm{new}}}(\mathbf w)\leq 0$. This construction satisfies both requirements in Eq.~\eqref{eq:cut_conditions}: for any feasible point $\mathbf w\in\mathcal Z_{\mathcal I}^{\mathrm{relax}}$, the lower-bound property ensures $l_{j_{\mathrm{new}}}(\mathbf w)\leq h_{\mathcal I}(\mathbf w)-\varepsilon\leq 0$; meanwhile, evaluating Eq.~\eqref{eq:new_cut} at $\mathbf w=\mathbf w^{t+1}$ makes the linear term vanish and yields $l_{j_{\mathrm{new}}}(\mathbf w^{t+1})=h_{\mathcal I}(\mathbf w^{t+1})-\varepsilon>0$, strictly cutting off the current candidate.

\noindent\textit{Removing Invalid Cuts.}
To bound the master-problem size and control relaxation complexity via periodic cut pruning~\cite{jiao2026privacy}, we identify inactive cuts whose dual multipliers remain below a threshold $\gamma_{\mathrm{del}}>0$ before and after the dual update:
\begingroup
\setlength{\abovedisplayskip}{5pt}
\setlength{\belowdisplayskip}{5pt}
\setlength{\abovedisplayshortskip}{3pt}
\setlength{\belowdisplayshortskip}{3pt}
\begin{equation}
\mathcal D^t=\{j\in\mathcal A^t\mid
\lambda_j^t<\gamma_{\mathrm{del}},\,
\tilde{\lambda}_j^{t+1}<\gamma_{\mathrm{del}}\}.
\label{eq:cut_deletion}
\end{equation}
\endgroup
At each maintenance step, cuts in $\mathcal D^t$ and their multipliers are removed, and any newly generated cut $j_{\mathrm{new}}$ is added with $\lambda_{j_{\mathrm{new}}}^{t+1}=0$, yielding $\mathcal A^{t+1}=(\mathcal A^t\setminus\mathcal D^t)\cup\{j_{\mathrm{new}}\}$ (or $\mathcal A^t\setminus\mathcal D^t$ if no cut is added); retained cuts keep $\tilde{\lambda}_j^{t+1}$ from Eq.~\eqref{eq:primal_dual_update}, while $\mathcal A^{t+1}=\mathcal A^t$ on non-maintenance iterations.

Whenever $\mathbf p$ leaves $\mathcal R_{\mathcal I}$, the affine response and cut set are reset; Algorithm~\ref{alg:tbs} summarizes the full procedure, with detailed proofs and derivations in Appendices~\ref{app:cutting-plane-validity} and~\ref{app:param-computation}.

\begin{algorithm}[t]
\caption{TBS via Cutting-Plane Optimization}
\label{alg:tbs}
\small
\begin{algorithmic}
\State \textbf{Init:} $t=0$, $\mathbf p^0\in\mathcal P$, $\mathbf z^0=\mathbf z^*(\mathbf p^0)$ with $(\mathcal I,\mathcal R_{\mathcal I})$ via Eq.~\eqref{eq:affine_response}, $\mathcal A^0=\emptyset$, $\{\lambda_j^0\}$, and $\mathbf w_{\mathrm{best}}=\mathbf w^0$.
\Repeat
    \State Estimate $\mathbf g_p^t,\mathbf g_z^t$; update $\mathbf p^{t+1},\mathbf z^{t+1},\{\tilde{\lambda}_j^{t+1}\}$ via Eq.~\eqref{eq:primal_dual_update};
    \If{$\mathbf p^{t+1}\notin\mathcal R_{\mathcal I}$}
        \State Recompute $\mathcal I$, $(\mathbf M_{\mathcal I},\mathbf q_{\mathcal I})$, and $\mathcal R_{\mathcal I}$ via Eq.~\eqref{eq:affine_response}; reset $\mathcal A^t=\emptyset$;
    \EndIf
    \State Compute $h_{\mathcal I}(\mathbf w^{t+1})$;
    \If{$h_{\mathcal I}(\mathbf w^{t+1})\leq\varepsilon$}
        \State Evaluate dev task objective and update $\mathbf w_{\mathrm{best}}$ if improved;
    \EndIf
    \If{$(t+1)\bmod k_{\mathrm{pre}}=0$ \textbf{and} $t<T_1$}
        \State Find invalid cuts $\mathcal D^t$ via Eq.~\eqref{eq:cut_deletion};
        \If{$h_{\mathcal I}(\mathbf w^{t+1})>\varepsilon$}
            \State Build cut $l_{j_{\mathrm{new}}}$ via Eq.~\eqref{eq:new_cut} with $\lambda_{j_{\mathrm{new}}}^{t+1}=0$;
        \EndIf
        \State Update $\mathcal A^{t+1}$, $\mathcal Q_{\mathcal I}^{t+1}$ (Eq.~\eqref{eq:outer_approx}), and $\{\lambda_j^{t+1}\}$;
    \Else
        \State $\mathcal A^{t+1}=\mathcal A^t$, $\lambda_j^{t+1}=\tilde{\lambda}_j^{t+1}$ ($\forall j\in\mathcal A^t$);
    \EndIf
    \State $t \leftarrow t+1$;
\Until{termination ($t=T_{\max}$).}
\State \textbf{Output:} best feasible candidate $\mathbf w_{\mathrm{best}}=(\mathbf p_{\mathrm{best}},\mathbf z_{\mathrm{best}})$.
\end{algorithmic}
\end{algorithm}

\subsection{Skill Bank Update and Deployment}
\label{sec:skill_deployment}
\noindent\textit{Discrete Recovery and Skill Bank Update.}
Given the best continuous candidate $\mathbf w_{\mathrm{best}}=(\mathbf p,\mathbf z)$ returned by Algorithm~\ref{alg:tbs}, TBS converts it into executable edits in two steps. First, under the retention budget $m$, TBS retains the $m$ traces with the largest weights in $\mathbf p$ and encodes them as a binary vector $\hat{\mathbf b}$, which determines the evidence-supported edit set. Second, TBS projects $\mathbf z$ onto the evidence-supported, mutually compatible binary feasible set $\mathcal V_d(\hat{\mathbf b})$ in Euclidean distance. Using the binary identity $\|\mathbf v-\mathbf z\|_2^2=\|\mathbf z\|_2^2+(\mathbf 1-2\mathbf z)^\top\mathbf v$, this projection linearizes into a 0-1 integer linear program~\cite{vielma2015mixed}:
\begingroup
\setlength{\abovedisplayskip}{3pt}
\setlength{\belowdisplayskip}{5pt}
\setlength{\abovedisplayshortskip}{3pt}
\setlength{\belowdisplayshortskip}{3pt}
\begin{equation}
\hat{\mathbf u}\in
\operatorname{arg\,min}_{\mathbf v\in\mathcal V_d(\hat{\mathbf b})}
(\mathbf 1-2\mathbf z)^\top\mathbf v.
\label{eq:edit_recovery}
\end{equation}
\endgroup
Fixed tie-breaking rules resolve ties in both steps. Applying the additions, deletions, and revisions specified by $\hat{\mathbf u}$ to $\mathcal B_0$ yields the shared deployment bank $\mathcal B_{\mathrm{TBS}}=\mathcal B(\hat{\mathbf u})$; feasibility and recovery stability are established in Appendix~\ref{app:recovery-feasibility-stability}.

\noindent\textit{Task-Specific Retrieval and Deployment.}
For a new task description $q$, TBS ranks skills in $\mathcal B_{\mathrm{TBS}}$ via a fixed similarity function $\mathrm{sim}$ and retrieves up to $k$ skills:
\begingroup
\setlength{\abovedisplayskip}{5pt}
\setlength{\belowdisplayskip}{5pt}
\setlength{\abovedisplayshortskip}{3pt}
\setlength{\belowdisplayshortskip}{3pt}
\begin{equation}
S(q)=
\operatorname{Top\text{-}\mathit{k}}_{s\in\mathcal B_{\mathrm{TBS}}}
\mathrm{sim}\!\left(q,d(s)\right),
\label{eq:skill_retrieval}
\end{equation}
\endgroup
where $d(s)$ denotes the retrieval description of skill $s$. The frozen agent conditions on $S(q)$ as context during execution, and Section~\ref{sec:tbs_formulation} reuses the same retrieval and execution pipeline to evaluate the task utility $F$ of candidate skill banks.

\subsection{Complexity Analysis}
\label{sec:complexity}

In this section, we analyze the computational complexity of Algorithm~\ref{alg:tbs}, where at most $A_{\max}$ active cuts are retained under Eq.~\eqref{eq:cut_deletion}. In each iteration, computing the redundancy gradient requires $\mathcal O(N^2)$ operations, estimating the feedback-driven directions $\mathbf g_p^t$ and $\mathbf g_z^t$ takes $\mathcal O(c_1(N+L))$ with per-scalar estimation cost $c_1$~\cite{sato2021gradient}, and updating the primal-dual variables over at most $A_{\max}$ cuts in Eq.~\eqref{eq:primal_dual_update} costs $\mathcal O(A_{\max}(N+L))$. Using the cached affine map $(\mathbf M_{\mathcal I},\mathbf q_{\mathcal I})$, both response verification and cut generation in Eq.~\eqref{eq:new_cut} require $\mathcal O(NL)$. Across $T_{\max}$ iterations, let $R$ denote the number of active-region switches (each costing $c_{\mathrm{qp}}$ to recompute Eq.~\eqref{eq:affine_response}) and $T_{\mathrm{feas}}\leq T_{\max}$ the number of response-feasible candidates evaluated on development tasks (each costing $c_{\mathrm{eval}}$). Combining these terms, the overall complexity of TBS is
\begingroup
\setlength{\abovedisplayskip}{5pt}
\setlength{\belowdisplayskip}{5pt}
\setlength{\abovedisplayshortskip}{3pt}
\setlength{\belowdisplayshortskip}{3pt}
\setlength{\jot}{0pt}
\medmuskip=2mu\relax
\begin{equation}
\begin{aligned}
\mathcal O\bigl(&T_{\max}
(N^2+NL+(c_1+A_{\max})(N+L))\\
&{}+R\,c_{\mathrm{qp}}
+T_{\mathrm{feas}}\,c_{\mathrm{eval}}\bigr).
\end{aligned}
\label{eq:overall_complexity}
\end{equation}
\endgroup
By caching affine responses ($R\ll T_{\max}$) and bounding the cut set by $A_{\max}$, TBS avoids repeated lower-level solves while providing a formal complexity guarantee.A component-wise breakdown and regional convergence guarantees are provided in Appendix~\ref{app:complexity-and-convergence}.

\begin{table*}[t]
\centering
\renewcommand{\arraystretch}{1.00}
\setlength{\tabcolsep}{2.5pt}
\small
\resizebox{0.75\textwidth}{!}{
\begin{tabular}{@{}clccccccccc@{}}
\toprule
Domain
& Dataset
& Refine
& ICL
& LIVE
& ExpeL
& ADAS
& SCOPE
& GEPA
& ReCreate
& TBS \\
\midrule

\multirow{2}{*}{SWE}
& \textit{Django}
& 62.4 & 63.7 & 61.5 & 63.6 & 62.8
& 63.1 & 62.3 & 63.9 & \textbf{68.2} \\

& \textit{SymPy}
& 63.3 & 61.3 & 61.8 & 61.2 & 62.7
& 63.5 & 63.9 & 65.4 & \textbf{72.1} \\

\midrule

\multirow{2}{*}{AppWorld}
& \textit{Normal}
& 63.8 & 64.7 & 64.3 & 65.3 & 66.2
& 65.8 & 66.4 & 68.4 & \textbf{74.2} \\

& \textit{Challenge}
& 49.6 & 51.3 & 48.4 & 50.2 & 51.5
& 53.4 & 52.7 & \textbf{56.2} & 56.0 \\

\midrule

\multirow{2}{*}{Finance}
& \textit{FiNER}
& 73.2 & 75.8 & 75.4 & 76.7 & 74.3
& 77.4 & 77.1 & 79.5 & \textbf{82.2} \\

& \textit{Formula}
& 76.5 & 75.3 & 78.7 & 80.6 & 82.3
& 84.9 & 81.4 & 84.6 & \textbf{92.0} \\

\midrule

Terminal
& \textit{TB2}
& 63.9 & 62.2 & 64.4 & 64.7 & 63.3
& 65.6 & 65.9 & 67.8 & \textbf{69.5} \\

\midrule

\multicolumn{2}{c}{\textbf{Average}}
& 64.7
& 64.9
& 64.9
& 66.0
& 66.2
& 67.7
& 67.1     
& 69.4
& \textbf{73.5} \\

\bottomrule
\end{tabular}
}
\caption{Main comparison results on various real-world agent benchmarks.}
\label{tab:main_results}
\vspace{-10pt}
\end{table*}

\section{EXPERIMENTS}
\label{sec:experiment}
\subsection{Experimental Setup}

\noindent\textbf{Datasets.}
We evaluate TBS on seven subsets across four domains---software engineering, interactive tool use, financial reasoning, and terminal execution: the \textit{Django} and \textit{SymPy} subsets of SWE-bench Verified~\cite{jimenez2024swebench,chowdhury2024swebenchverified}, the \textit{Normal} and \textit{Challenge} splits of AppWorld~\cite{trivedi2024appworld}, the financial benchmarks \textit{FiNER}~\cite{loukas2022finer} and \textit{Formula}~\cite{wang2025finlora}, and the command-line benchmark Terminal-Bench 2.0 Verified~\cite{merrill2026terminalbench}.
These benchmarks span repository-level code repair, multi-step API interaction, financial extraction and numerical reasoning, and containerized terminal execution (see Appendix~\ref{app:datasets} for split details and evaluation metrics).

\noindent\textbf{Baselines.}
We compare TBS against eight baselines.
Non-evolving methods include \textbf{Self-Refine (Refine)}~\cite{madaan2023selfrefine} for iterative self-feedback refinement and \textbf{In-Context Learning (ICL)}~\cite{min2022icl} with task demonstrations.
Adaptive methods include \textbf{ExpeL}~\cite{zhao2024expel} for experience distillation; \textbf{SCOPE}~\cite{pei2025scope} and \textbf{GEPA}~\cite{agrawal2025gepa} for trace- and reflection-driven prompt evolution; and \textbf{Live-SWE-agent (LIVE)}~\cite{xia2025liveswe}, \textbf{ADAS}~\cite{hu2025adas}, and \textbf{ReCreate}~\cite{hao2026recreate} for agent design search and scaffold evolution.
For the granularity comparison in Table~\ref{tab:granularity}, we also include trajectory- and keypoint-level extraction following ReMe~\cite{cao-etal-2026-remember}.

\noindent\textbf{Implementation Details.}
Unless otherwise specified, we employ \texttt{DeepSeek-V4-Flash} as the frozen execution model for efficiency and \texttt{Qwen3.7-Max} as the reflection model for skill construction and editing, both via APIs.
Following Algorithm~\ref{alg:tbs}, we set the trace budget to $m=2$, cap active cuts at $A_{\max}=64$, and retrieve $k=6$ skills per task from the frozen bank $\mathcal B_{\mathrm{TBS}}$; executions are limited to 50 steps with traces truncated at 8,000 characters.
We use 20--100 development instances for optimization and 30--417 held-out instances for evaluation.
Detailed data splits and prompts are provided in Appendices~\ref{app:datasets} and~\ref{app:prompts}.

\subsection{Main Results}
\label{sec:main_results}
\noindent\textbf{Main Results Analysis.}
Table~\ref{tab:main_results} reports the overall performance of TBS across four domains: software engineering, interactive agents, financial reasoning, and terminal execution.
TBS achieves the best results on six of the seven subtasks, with an average score of 73.5, representing a 5.9\% relative improvement over the strongest baseline, ReCreate, and demonstrating its effectiveness across diverse and complex tasks.
This performance advantage can be attributed to how TBS selects and utilizes historical traces.
Compared with existing methods that rely on heuristic signals for trace selection, TBS leverages downstream task feedback to identify high-value source traces and further integrates complementary information across traces, enabling agents to learn more reusable skills.

\begin{figure}[t]
    \centering
    \includegraphics[
        width=1.0\columnwidth,
        trim=25 25 25 25,
        clip
    ]{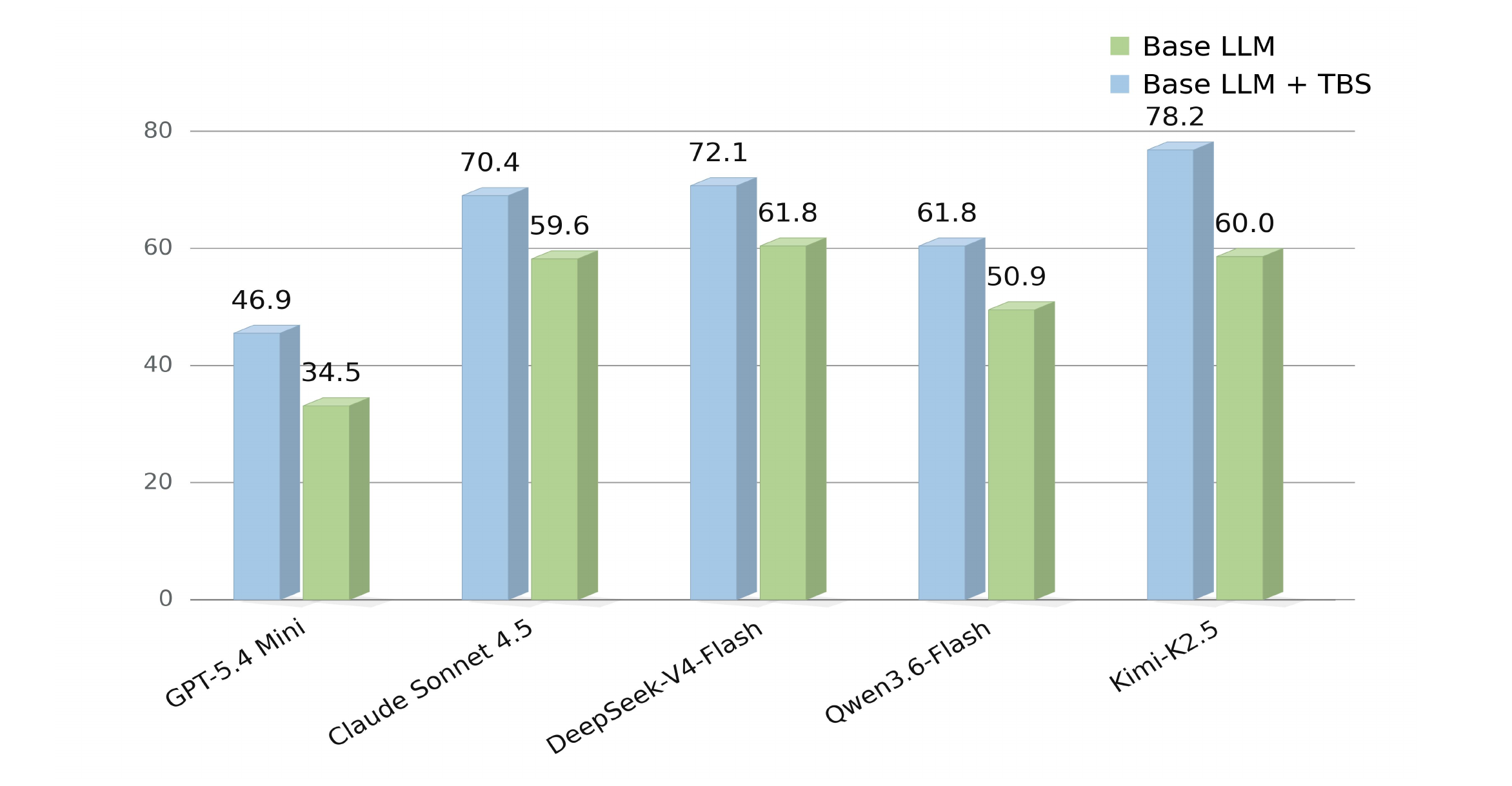}
    \caption{TBS performance gains across LLMs.}
    \label{fig:backbone_comparison}
\end{figure}

\noindent\textbf{Performance Across LLM Backbones.}
To further evaluate the generalizability of TBS across different LLM backbones, we conduct experiments on the SymPy subset of SWE-bench Verified while keeping the agent configuration unchanged. As shown in Figure~\ref{fig:backbone_comparison}, TBS consistently improves performance across all five backbones, with an average improvement of 12.5\%. These results demonstrate that the benefits of TBS are not tied to a specific backbone, further validating the cross-model applicability of trace-guided skill generation and bilevel optimization.

\begin{table}[!t]
\centering
\small
\begin{tabular}{lcc}
\toprule
Granularity & SymPy & Normal \\
\midrule
Trajectory-level & 68.2 & 69.6 \\
Keypoint-level & 71.5 & 72.8 \\
\textbf{Skill-level} & \textbf{72.1} & \textbf{74.1} \\
\bottomrule
\end{tabular}
\caption{Ablation study on trace extraction granularity.}
\label{tab:granularity}
\vspace{-5pt}
\end{table}

\subsection{Ablation Study}
We conduct ablation experiments on the \textit{SymPy} subset of
SWE-bench Verified and the \textit{Normal} split of AppWorld.

\noindent\textbf{Granularity Ablations.}
To investigate the impact of trace extraction granularity on skill learning, we compare three strategies: trajectory-level extraction, keypoint-level extraction, and skill-level extraction. As shown in Table~\ref{tab:granularity}, trajectory-level extraction tends to retain redundant execution details, whereas keypoint-level extraction, although reducing irrelevant information, may lose the relationships between critical actions and environmental feedback. In contrast, skill-level filter redundant information while preserving essential execution dependencies, providing more informative evidence for skill learning.

\noindent\textbf{Component Ablations.}
 Table~\ref{tab:ablation} ablates hierarchical separation, bilevel optimization, and downstream feedback; removing any degrades performance on both tasks. Specifically, removing hierarchical separation reduces trace retention and skill editing to flat joint search, losing their dependency; replacing bilevel with alternating optimization weakens upper--lower coordination; and removing downstream feedback prevents assessing trace value by deployed skill utility, causing the largest drop. These results confirm their complementary roles in coordinating trace retention and skill learning.

\begin{table}[!t]
\centering
\small
\begin{tabular}{lcc}
\toprule
Variants & SymPy & Normal \\
\midrule
\textbf{TBS} & \textbf{72.1} & \textbf{74.1} \\
{\footnotesize w/o Hierarchy (\textit{Joint Search})} & 70.9 & 73.2 \\
{\footnotesize w/o Bilevel (\textit{Alternating})} & 69.6 & 72.8 \\
{\footnotesize w/o Feedback (\textit{Two-stage})}  & 67.2 & 69.4 \\
\bottomrule
\end{tabular}
\caption{Ablation study of the key components in TBS.}
\label{tab:ablation}
\vspace{-10pt}
\end{table}

\begin{figure}[t]
    \centering
    \includegraphics[width=0.82\columnwidth]{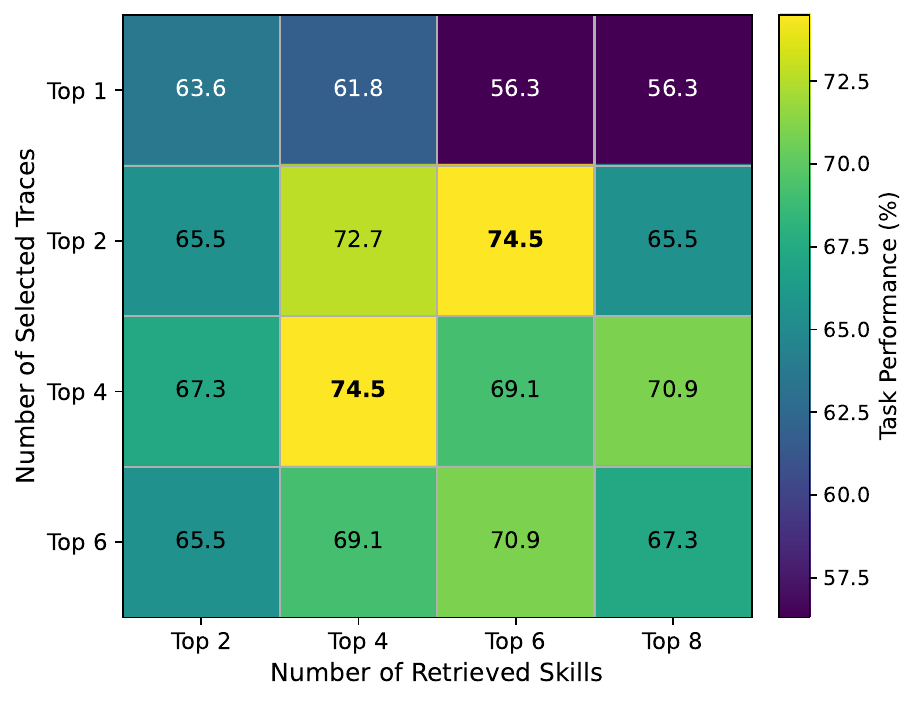}
    \caption{Impact of trace--skill budgets.}
    \label{fig:trace_skill}
\vspace{-10pt}
\end{figure}

\subsection{Sensitivity Analysis}
We analyze the sensitivity of TBS to two budgets: the number of selected source traces ($m$) and retrieved skills ($k$). In Figure~\ref{fig:trace_skill}, task performance varies non-monotonically across their combinations, peaking when both budgets are balanced. When $m$ is too small, selected traces provide insufficient evidence support for skill editing, while a small $k$ limits task guidance during execution. Conversely, overly large budgets introduce noisy traces during skill updating and inject redundant or conflicting skills into the deployment context, degrading downstream utility.

\subsection{Cost Efficiency}
\label{sec:cost}
\begin{figure}[t]
    \centering
    \includegraphics[width=\columnwidth]{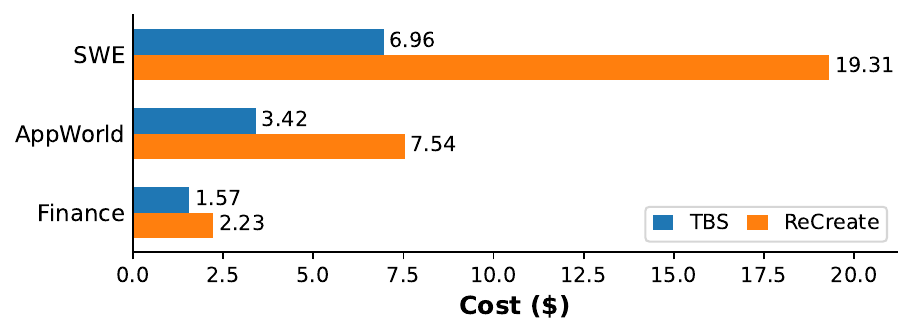}
    \caption{Optimization-stage cost comparison.}
    \label{fig:cost_comparison}
\end{figure}

As shown in Figure~\ref{fig:cost_comparison}, TBS consistently incurs lower optimization-stage costs than the runner-up baseline ReCreate across software engineering, interactive agents, and financial reasoning, reducing SWE cost from \$19.31 to \$6.96 (a 64.0\% reduction). Benefiting from the algorithmic efficiency of our cutting-plane solver (Section~\ref{sec:regional_cutting_plane}) and informative trace and downstream feedback, TBS converges on a small development set in few iterations even with a strong reflection model. In contrast, ReCreate requires multiple rounds of scaffold updates, incurring higher overhead.

\section{Conclusion}
We propose TBS, a trace-guided bilevel skill learning framework that jointly formulates source trace retention and skill learning as a bilevel optimization problem. TBS assesses the value of experience through the task utility of the updated skill bank and guides skill updates under evidence support and edit compatibility constraints. We further construct a single-level model with a response constraint, develop a cutting-plane algorithm featuring region verification and cut maintenance, and provide theoretical analysis. Experiments across multiple benchmarks and models show that TBS improves task performance with broad cross-model applicability and efficient optimization.

\section*{Limitations}
We propose TBS to jointly optimize trace retention and skill bank updating from execution traces.
Despite its strong performance, there are several limitations to consider.
First, since TBS optimizes offline over a fixed edit set and deploys a frozen bank, it cannot adapt online to shifting task distributions.
Second, relying on imperfect reflection models (\textit{e.g.}, \texttt{Qwen3.7-Max}) and automated evaluators may introduce inaccuracies and restrict use on open-ended tasks.
Third, TBS currently targets a single agent; in future work, we plan to extend it to multi-agent systems for cross-agent skill sharing and decentralized bilevel optimization.

\bibliography{references}

\appendix

\section{Problem setup, notation, and skill bank construction}\label{app:notation-setup}

This appendix summarizes the core notation used throughout Section~\ref{sec:method}  and details the construction of the initial skill bank, candidate edit set, and development-set utility evaluator.

\begin{table}[!t]
\centering
\footnotesize
\setlength{\tabcolsep}{3.5pt}
\renewcommand{\arraystretch}{1.02}
\begin{tabularx}{\columnwidth}{@{}lX@{}}
\toprule
Notation & Explanation \\
\midrule
$\mathcal{A}$ & Frozen language agent \\
$\mathcal{T}, \tau_j, N$ & $N$ dev execution traces; $\mathcal{T} = \{\tau_j\}_{j=1}^N$ \\
$\mathcal{B}_0, \mathcal{B}(u)$ & Initial and updated skill bank; deployed $\mathcal{B}_{\text{TBS}} = \mathcal{B}(\hat{u})$ \\
$\mathcal{E}, e_l, L$ & $L$ candidate edits (add/delete/revise); $\mathcal{E} = \{e_l\}_{l=1}^L$ \\
$x_i, M, R_i$ & $M$ dev tasks $\{x_i\}_{i=1}^M$ and evaluator $R_i$ \\
$F(\mathcal{B})$ & Average dev task utility of bank $\mathcal{B}$ \\
$m, \mathcal{P}$ & Trace budget; $\mathcal{P} = \{p \in [0,1]^N : \mathbf{1}^\top p = m\}$ \\
$b, u$ & Binary trace ($b \in \{0,1\}^N$) and edit ($u \in \{0,1\}^L$) plans; recovered $\hat{b}, \hat{u}$ \\
$p, z, w$ & Continuous weights $p \in \mathcal{P}$, edit state $z \in \mathcal{V}_c(p)$, joint $w = (p^\top, z^\top)^\top \in \Omega$ \\
$\mathcal{V}_d(b), \mathcal{V}_c(p)$ & Discrete and continuous feasible edit sets \\
$W, K_\tau$ & Trace-to-edit support ($\mathbb{R}^{N \times L}$) and trace similarity ($\mathbb{R}^{N \times N}$) matrices \\
$H, C, G$ & Evidence ($Hv \le Cb, Cp$) and compatibility ($Gv \le \mathbf{1}$) matrices; stacked $Av \le d(p)$ \\
$\beta, \lambda_{\text{red}}$ & Edit cost ($\beta > 0$) and redundancy ($\lambda_{\text{red}} \ge 0$) weights \\
$u^*(b), z^*(p)$ & Optimal discrete edit plan and unique continuous response \\
$h(p, z), \epsilon$ & Response distance $\frac{1}{2}\|z - z^*(p)\|_2^2$ ($h_{\mathcal{I}}$ on $\mathcal{R}_{\mathcal{I}}$) and tolerance $\epsilon \ge 0$ \\
$\mathcal{I}, \mathcal{R}_{\mathcal{I}}$ & Active constraint set and validity region; $\Omega_{\mathcal{I}} = \{w \in \Omega \mid p \in \mathcal{R}_{\mathcal{I}}\}$ \\
$M_{\mathcal{I}}, q_{\mathcal{I}}$ & Cached affine map ($z_{\mathcal{I}}(p) = M_{\mathcal{I}}p + q_{\mathcal{I}}$) and multipliers $\mu_{\mathcal{I}}(p)$ \\
$\mathcal{Z}_{\mathcal{I}}^{\text{relax}}, \mathcal{Q}_{\mathcal{I}}^t$ & Tolerance-feasible set ($h_{\mathcal{I}} \le \epsilon$) and outer approximation at step $t$ \\
$l_j(w), \lambda_j$ & $j$-th linear cut ($a_j^\top p + b_j^\top z + c_j \le 0$) and dual multiplier ($\lambda_j \ge 0$) \\
$\mathcal{A}^t, \mathcal{D}^t$ & Active cuts ($|\mathcal{A}^t| \le A_{\max}$) and pruned cuts ($< \gamma_{\text{del}}$) at step $t$ \\
$g_p^t, g_z^t$ & Estimated objective update directions for $p, z$ at step $t$ \\
$\eta_p, \eta_z, \eta_\lambda$ & Primal-dual step sizes for $p$, $z$, and $\lambda_j$ \\
$T_{\max}, T_1, k_{\text{pre}}$ & Max iterations, cut-maintenance horizon, and interval \\
$q, S(q), k$ & Task query, top-$k$ retrieved skills via $\operatorname{sim}(q, d(s))$, and budget \\
\bottomrule
\end{tabularx}
\caption{Summary of notations and their corresponding explanations in TBS.}
\label{tab:notation}
\end{table}

\noindent\textit{Execution traces and initial skill bank construction.}
Consider a language agent $\mathcal A$ equipped with a frozen execution model, and let $\mathcal T=\{\tau_j\}_{j=1}^N$ denote the execution traces collected during development. Each trace $\tau_j$ is a contiguous, skill-related segment of an execution trajectory that records the agent's actions and resulting environmental feedback; distinct segments may overlap. Following~\cite{wang2025agent}, a skill represents a reusable procedure distilled from execution experience. A reflection model jointly analyzes $\mathcal T$ to construct the initial skill bank $\mathcal B_0$, extracting effective procedures from successful traces while identifying failure causes and applicability limits from failed traces. Each skill in $\mathcal B_0$ is stored as a structured record specifying its description, applicability conditions, execution steps, failure handling, and source traces.

\noindent\textit{Candidate edit generation and binary encoding.}
Building on experience-based refinement~\cite{zhao2024expel}, the reflection model compares trace feedback against $\mathcal B_0$ to identify missing procedures, redundant or ineffective skills, and entries requiring revision. This step yields the candidate edit set $\mathcal E=\{e_\ell\}_{\ell=1}^L$, where each edit adds, deletes, or revises a skill and stores its operation type, target skill, edit content, source traces, and evidence requirements. Both $\mathcal E$ and its trace-to-edit evidence relations remain fixed throughout each optimization run. We encode trace retention by the binary vector $\mathbf b\in\{0,1\}^N$, where $b_j=1$ indicates that trace $\tau_j$ is retained, and skill editing by $\mathbf u\in\{0,1\}^L$, where $u_\ell=1$ indicates that edit $e_\ell$ is applied. Applying the selected edits in $\mathbf u$ to $\mathcal B_0$ produces the updated skill bank $\mathcal B(\mathbf u)$.

\noindent\textit{Development task utility evaluation.}
Let $\{x_i\}_{i=1}^M$ be the set of development tasks used to evaluate candidate skill banks. For each task $x_i$, a fixed similarity-based retrieval rule selects up to $k$ skills from a bank $\mathcal B$, denoted by $S_i(\mathcal B)$. The average task utility of $\mathcal B$ is defined as
\begin{equation}
F(\mathcal B)
= \frac{1}{M}\sum_{i=1}^M \mathbb E\bigl[R_i\bigl(\mathcal A(x_i;\,S_i(\mathcal B))\bigr)\bigr],
\label{eq:bank_utility}
\end{equation}
where $R_i$ is the task-specific evaluator for $x_i$ and the expectation accounts for execution randomness. All development tasks share the same updated skill bank, while the execution model, retrieval rule, and evaluators remain fixed during optimization. Accordingly, the task utility gain of an edit vector $\mathbf u$ over the initial bank is $F(\mathcal B(\mathbf u))-F(\mathcal B_0)$.

\section{Cutting-plane validity and tightening}\label{app:cutting-plane-validity}

This appendix establishes the outer-approximation validity, strict separation, and monotonic tightening properties of the linear cutting planes generated by Algorithm~\ref{alg:tbs} within a verified region $\Omega_{\mathcal I}$.

\noindent\textit{Exact residual identity.}
Fix a nonempty verified region $\Omega_{\mathcal I}$ with cached affine response $\mathbf z_{\mathcal I}(\mathbf p)=\mathbf M_{\mathcal I}\mathbf p+\mathbf q_{\mathcal I}$ from Eq.~\eqref{eq:affine_response}. Writing $\mathbf w=(\mathbf p^\top,\mathbf z^\top)^\top\in\mathbb R^{N+L}$ and $\mathbf J_{\mathcal I}:=[-\mathbf M_{\mathcal I},\,\mathbf I_L]\in\mathbb R^{L\times(N+L)}$, the response residual is affine in $\mathbf w$:
\begin{equation}
\mathbf r(\mathbf w):=\mathbf z-\mathbf M_{\mathcal I}\mathbf p-\mathbf q_{\mathcal I}=\mathbf J_{\mathcal I}\mathbf w-\mathbf q_{\mathcal I}.
\label{eq:app-residual-def}
\end{equation}
Accordingly, $h_{\mathcal I}(\mathbf w)=\frac{1}{2}\|\mathbf r(\mathbf w)\|_2^2$ has gradient $\nabla h_{\mathcal I}(\mathbf w)=\mathbf J_{\mathcal I}^\top\mathbf r(\mathbf w)$ and constant Hessian $\nabla^2 h_{\mathcal I}(\mathbf w)=\mathbf J_{\mathcal I}^\top\mathbf J_{\mathcal I}\succeq\mathbf 0$, confirming convexity over $\Omega_{\mathcal I}$~\cite{bubeck2015convex}. Expanding $\frac{1}{2}\|\mathbf r(\mathbf w')+(\mathbf r(\mathbf w)-\mathbf r(\mathbf w'))\|_2^2$ with $\mathbf r(\mathbf w)-\mathbf r(\mathbf w')=\mathbf J_{\mathcal I}(\mathbf w-\mathbf w')$ gives, for any $\mathbf w,\mathbf w'\in\Omega_{\mathcal I}$,
\begin{equation}
\begin{aligned}
& h_{\mathcal I}(\mathbf w)
= h_{\mathcal I}(\mathbf w')+\nabla h_{\mathcal I}(\mathbf w')^\top(\mathbf w-\mathbf w') \\
&\quad +\tfrac{1}{2}\|\mathbf r(\mathbf w)-\mathbf r(\mathbf w')\|_2^2.
\end{aligned}
\label{eq:app-exact-quadratic}
\end{equation}
Comparing Eq.~\eqref{eq:app-exact-quadratic} with Eq.~\eqref{eq:new_cut}, the linear cut $l_{\mathbf w'}(\mathbf w):=h_{\mathcal I}(\mathbf w')-\varepsilon+\nabla h_{\mathcal I}(\mathbf w')^\top(\mathbf w-\mathbf w')$ generated at any $\mathbf w'\in\Omega_{\mathcal I}$ satisfies the exact identity
\begin{equation}
l_{\mathbf w'}(\mathbf w)
= h_{\mathcal I}(\mathbf w)-\varepsilon-\tfrac{1}{2}\|\mathbf r(\mathbf w)-\mathbf r(\mathbf w')\|_2^2.
\label{eq:app-cut-identity}
\end{equation}

\noindent\textit{Outer-approximation validity.}
\begin{proposition}[Outer-approximation validity]\label{prop:relaxation}
Within a verified region $\Omega_{\mathcal I}$, let $\mathcal Z_{\mathcal I}^0:=\{\mathbf w\in\Omega_{\mathcal I}\mid h_{\mathcal I}(\mathbf w)=0\}$ be the exact lower-level optimal set and $\mathcal Z_{\mathcal I}^{\mathrm{relax}}$ be its $\varepsilon$-relaxation in Eq.~\eqref{eq:relax_feasible_set}. At every iteration $t\geq 0$ within $\Omega_{\mathcal I}$---regardless of cut deletions via Eq.~\eqref{eq:cut_deletion}---the polyhedral approximation $\mathcal Q_{\mathcal I}^{t+1}$ in Eq.~\eqref{eq:outer_approx} satisfies
\begin{equation}
\mathcal Z_{\mathcal I}^0 \subseteq \mathcal Z_{\mathcal I}^{\mathrm{relax}} \subseteq \mathcal Q_{\mathcal I}^{t+1}.
\label{eq:app-prop1-inclusion}
\end{equation}
\end{proposition}

\begin{proof}
Because Algorithm~\ref{alg:tbs} resets $\mathcal A^t=\emptyset$ whenever the iterate exits $\mathcal R_{\mathcal I}$, every active cut $j\in\mathcal A^{t+1}$ was generated at some earlier iterate $\mathbf w^{(j)}\in\Omega_{\mathcal I}$ under the same affine map $(\mathbf M_{\mathcal I},\mathbf q_{\mathcal I})$. Applying Eq.~\eqref{eq:app-cut-identity} to any $\mathbf w\in\mathcal Z_{\mathcal I}^{\mathrm{relax}}$ yields
\begin{equation}
\begin{aligned}
l_j(\mathbf w)
&= h_{\mathcal I}(\mathbf w)-\varepsilon-\tfrac{1}{2}\|\mathbf r(\mathbf w)-\mathbf r(\mathbf w^{(j)})\|_2^2 \\
&\leq h_{\mathcal I}(\mathbf w)-\varepsilon \leq 0,
\end{aligned}
\label{eq:app-prop1-bound}
\end{equation}
where the first inequality uses nonnegativity of the squared norm and the second uses $h_{\mathcal I}(\mathbf w)\leq\varepsilon$. Since Eq.~\eqref{eq:app-prop1-bound} holds for all $j\in\mathcal A^{t+1}$ (and deleting cuts in $\mathcal D^t$ only removes linear constraints), every $\mathbf w\in\mathcal Z_{\mathcal I}^{\mathrm{relax}}$ lies in $\mathcal Q_{\mathcal I}^{t+1}$. Finally, $\varepsilon\geq 0$ implies $\mathcal Z_{\mathcal I}^0\subseteq\mathcal Z_{\mathcal I}^{\mathrm{relax}}$, establishing Eq.~\eqref{eq:app-prop1-inclusion}.
\end{proof}

\noindent\textit{Strict separation and monotonic tightening.}
\begin{proposition}[Separation and monotonic tightening]\label{prop:separation}
For any response-infeasible point $\mathbf w'\in\Omega_{\mathcal I}$ with $h_{\mathcal I}(\mathbf w')>\varepsilon$, the new cut $l_{j_{\mathrm{new}}}(\mathbf w)\leq 0$ in Eq.~\eqref{eq:new_cut} strictly separates $\mathbf w'$ from $\mathcal Z_{\mathcal I}^{\mathrm{relax}}$ with positive margin $l_{j_{\mathrm{new}}}(\mathbf w')=h_{\mathcal I}(\mathbf w')-\varepsilon$:
\begin{equation}
\begin{cases}
l_{j_{\mathrm{new}}}(\mathbf w)\leq 0, & \forall \mathbf w\in\mathcal Z_{\mathcal I}^{\mathrm{relax}},\\
l_{j_{\mathrm{new}}}(\mathbf w')>0.
\end{cases}
\label{eq:app-prop2-sep}
\end{equation}
On any maintenance step without cut deletion ($\mathcal D^t=\emptyset$), the polyhedral outer approximation tightens monotonically, $\mathcal Z_{\mathcal I}^{\mathrm{relax}}\subseteq\mathcal Q_{\mathcal I}^{t+1}\subseteq\mathcal Q_{\mathcal I}^t$, with strict inclusion $\mathcal Q_{\mathcal I}^{t+1}\subsetneq\mathcal Q_{\mathcal I}^t$ whenever $\mathbf w'\in\mathcal Q_{\mathcal I}^t$.
\end{proposition}

\begin{proof}
The first branch of Eq.~\eqref{eq:app-prop2-sep} follows directly from Eq.~\eqref{eq:app-prop1-bound} for $\mathbf w^{(j_{\mathrm{new}})}=\mathbf w'$. Evaluating Eq.~\eqref{eq:app-cut-identity} at $\mathbf w=\mathbf w'$ sets $\|\mathbf r(\mathbf w')-\mathbf r(\mathbf w')\|_2^2=0$, yielding $l_{j_{\mathrm{new}}}(\mathbf w')=h_{\mathcal I}(\mathbf w')-\varepsilon>0$ and verifying the second branch~\cite{jiao2023asynchronous}. When $\mathcal D^t=\emptyset$, adding $j_{\mathrm{new}}$ updates the polyhedron to $\mathcal Q_{\mathcal I}^{t+1}=\mathcal Q_{\mathcal I}^t\cap\{\mathbf w\in\Omega_{\mathcal I}\mid l_{j_{\mathrm{new}}}(\mathbf w)\leq 0\}$, which immediately gives $\mathcal Z_{\mathcal I}^{\mathrm{relax}}\subseteq\mathcal Q_{\mathcal I}^{t+1}\subseteq\mathcal Q_{\mathcal I}^t$ by Proposition~\ref{prop:relaxation}. If in addition $\mathbf w'\in\mathcal Q_{\mathcal I}^t$, then $\mathbf w'\in\mathcal Q_{\mathcal I}^t\setminus\mathcal Q_{\mathcal I}^{t+1}$ since $l_{j_{\mathrm{new}}}(\mathbf w')>0$, establishing $\mathcal Q_{\mathcal I}^{t+1}\subsetneq\mathcal Q_{\mathcal I}^t$.
\end{proof}

\noindent\textit{Effect of cut deletion.}
When $\mathcal D^t\neq\emptyset$, discarding inactive cuts via Eq.~\eqref{eq:cut_deletion} relaxes the nested monotonicity $\mathcal Q_{\mathcal I}^{t+1}\subseteq\mathcal Q_{\mathcal I}^t$, yet Proposition~\ref{prop:relaxation} guarantees that outer-approximation validity ($\mathcal Z_{\mathcal I}^{\mathrm{relax}}\subseteq\mathcal Q_{\mathcal I}^{t+1}$) holds unconditionally. The cumulative effect of deletions on response-violating checks is bounded explicitly in Appendix~\ref{app:complexity-and-convergence}.

\section{Computation of affine response, cut parameters, and update directions}\label{app:param-computation}

This appendix derives the closed-form expressions for the piecewise-affine lower-level response in Eq.~\eqref{eq:affine_response}, the cutting-plane parameters in Eq.~\eqref{eq:new_cut}, and the primal-dual update directions and projections in Eq.~\eqref{eq:primal_dual_update}.

\noindent\textit{KKT derivation of the affine response.}
For a given trace weight vector $\mathbf p\in\mathcal P$, collecting the evidence, compatibility, and box constraints $\mathbf v\in[0,1]^L$ of Eq.~\eqref{eq:continuous_bilevel} into $\mathbf A\mathbf v\leq\mathbf d(\mathbf p)$ yields $\mathbf A=[\mathbf H^\top,\mathbf G^\top,\mathbf I_L,-\mathbf I_L]^\top$ and $\mathbf d(\mathbf p)=\mathbf D_p\mathbf p+\mathbf d_0$, with $\mathbf D_p=[\mathbf C^\top,\mathbf 0,\mathbf 0,\mathbf 0]^\top$ and $\mathbf d_0=[\mathbf 0^\top,\mathbf 1^\top,\mathbf 1_L^\top,\mathbf 0_L^\top]^\top$. When $\mathbf C$ is entrywise nonnegative, $\mathbf v=\mathbf 0$ is always feasible, so $\mathcal V_c(\mathbf p)$ is nonempty. Because the lower-level objective $\frac{\beta}{2}\|\mathbf v\|_2^2-\mathbf p^\top\mathbf W\mathbf v$ is $\beta$-strongly convex ($\beta>0$) and all constraints are affine, the KKT conditions are both necessary and sufficient for global optimality~\cite{amos2017optnet,bubeck2015convex}. Let $\mathcal I$ index the constraints active with equality at $\mathbf z^*(\mathbf p)$, and let $\mathbf A_{\mathcal I}$, $\mathbf D_{p,\mathcal I}$, $\mathbf d_{0,\mathcal I}$, and $\boldsymbol\mu_{\mathcal I}$ denote the corresponding row submatrices and multipliers. Since inactive multipliers vanish, the KKT conditions reduce to the linear system~\cite{arnstrom2024high}:
\begin{equation}
\begin{bmatrix}
\beta\mathbf I_L & \mathbf A_{\mathcal I}^\top \\
\mathbf A_{\mathcal I} & \mathbf 0
\end{bmatrix}
\begin{bmatrix}
\mathbf z_{\mathcal I}(\mathbf p) \\
\boldsymbol\mu_{\mathcal I}(\mathbf p)
\end{bmatrix}
=
\begin{bmatrix}
\mathbf W^\top\mathbf p \\
\mathbf D_{p,\mathcal I}\mathbf p+\mathbf d_{0,\mathcal I}
\end{bmatrix}.
\label{eq:app-kkt-sys}
\end{equation}
Solving the first block row for $\mathbf z_{\mathcal I}(\mathbf p)=\frac{1}{\beta}(\mathbf W^\top\mathbf p-\mathbf A_{\mathcal I}^\top\boldsymbol\mu_{\mathcal I}(\mathbf p))$ and substituting it into the second gives
\begin{equation}
\mathbf S_{\mathcal I}\boldsymbol\mu_{\mathcal I}(\mathbf p)
= (\mathbf A_{\mathcal I}\mathbf W^\top-\beta\mathbf D_{p,\mathcal I})\mathbf p
- \beta\mathbf d_{0,\mathcal I},
\label{eq:app-schur-sys}
\end{equation}
where $\mathbf S_{\mathcal I}:=\mathbf A_{\mathcal I}\mathbf A_{\mathcal I}^\top$. Under linear independence constraint qualification (LICQ), $\mathbf S_{\mathcal I}\succ 0$ is invertible, so solving Eq.~\eqref{eq:app-schur-sys} yields the affine multiplier map $\boldsymbol\mu_{\mathcal I}(\mathbf p)$ and substituting it back into $\mathbf z_{\mathcal I}(\mathbf p)$ produces $\mathbf z_{\mathcal I}(\mathbf p)=\mathbf M_{\mathcal I}\mathbf p+\mathbf q_{\mathcal I}$ in Eq.~\eqref{eq:affine_response} with
\begin{equation}
\begin{aligned}
\mathbf M_{\mathcal I} ={}& \frac{1}{\beta}\bigl(\mathbf I_L-\mathbf A_{\mathcal I}^\top\mathbf S_{\mathcal I}^{-1}\mathbf A_{\mathcal I}\bigr)\mathbf W^\top \\
&\quad + \mathbf A_{\mathcal I}^\top\mathbf S_{\mathcal I}^{-1}\mathbf D_{p,\mathcal I}, \\[4pt]
\mathbf q_{\mathcal I} ={}& \mathbf A_{\mathcal I}^\top\mathbf S_{\mathcal I}^{-1}\mathbf d_{0,\mathcal I}.
\end{aligned}
\label{eq:app-mq}
\end{equation}
When $\mathcal I=\emptyset$, Eq.~\eqref{eq:app-mq} simplifies to $\mathbf M_\emptyset=\frac{1}{\beta}\mathbf W^\top$ and $\mathbf q_\emptyset=\mathbf 0$; at degenerate vertices where $\mathbf A_{\mathcal I}$ is rank-deficient, a full-row-rank working set $\tilde{\mathcal I}\subseteq\mathcal I$ is extracted following standard mp-QP degeneracy handling~\cite{arnstrom2024high}. Because both $\mathbf z_{\mathcal I}(\mathbf p)$ and $\boldsymbol\mu_{\mathcal I}(\mathbf p)$ are affine in $\mathbf p$, the validity region $\mathcal R_{\mathcal I}=\{\mathbf p\in\mathcal P\mid \mathbf A\mathbf z_{\mathcal I}(\mathbf p)\leq\mathbf d(\mathbf p),\ \boldsymbol\mu_{\mathcal I}(\mathbf p)\geq\mathbf 0\}$ is verified via linear inequalities alone.

\noindent\textit{Closed-form cutting-plane parameters.}
At iterate $\mathbf w^{t+1}=((\mathbf p^{t+1})^\top,(\mathbf z^{t+1})^\top)^\top\in\Omega_{\mathcal I}$, let $\mathbf r^{t+1}:=\mathbf r(\mathbf w^{t+1})=\mathbf J_{\mathcal I}\mathbf w^{t+1}-\mathbf q_{\mathcal I}$ denote the response residual in Eq.~\eqref{eq:app-residual-def}, so that $h_{\mathcal I}(\mathbf w^{t+1})=\frac{1}{2}\|\mathbf r^{t+1}\|_2^2$. From $\nabla h_{\mathcal I}(\mathbf w)=\mathbf J_{\mathcal I}^\top\mathbf r(\mathbf w)$ in Appendix~\ref{app:cutting-plane-validity}, the block gradients are
\begin{equation}
\nabla_{\mathbf p}h_{\mathcal I}(\mathbf w^{t+1})=-\mathbf M_{\mathcal I}^\top\mathbf r^{t+1},
\quad
\nabla_{\mathbf z}h_{\mathcal I}(\mathbf w^{t+1})=\mathbf r^{t+1}.
\label{eq:app-grad-h}
\end{equation}
Substituting Eq.~\eqref{eq:app-grad-h} into Eq.~\eqref{eq:new_cut} and matching the canonical linear form $l_{j_{\mathrm{new}}}(\mathbf w)=\mathbf a_{j_{\mathrm{new}}}^\top\mathbf p+\mathbf b_{j_{\mathrm{new}}}^\top\mathbf z+c_{j_{\mathrm{new}}}\leq 0$~\cite{jiao2023asynchronous,ma2026asyndbt} yields
\begin{equation}
\begin{aligned}
\mathbf a_{j_{\mathrm{new}}} &= -\mathbf M_{\mathcal I}^\top\mathbf r^{t+1}, \qquad
\mathbf b_{j_{\mathrm{new}}} = \mathbf r^{t+1}, \\
c_{j_{\mathrm{new}}}
&= -\tfrac{1}{2}\|\mathbf r^{t+1}\|_2^2-(\mathbf r^{t+1})^\top\mathbf q_{\mathcal I}-\varepsilon,
\end{aligned}
\label{eq:app-cut-abc}
\end{equation}
where $c_{j_{\mathrm{new}}}$ follows from $\nabla h_{\mathcal I}(\mathbf w^{t+1})^\top\mathbf w^{t+1}=(\mathbf r^{t+1})^\top\mathbf J_{\mathcal I}\mathbf w^{t+1}=\|\mathbf r^{t+1}\|_2^2+(\mathbf r^{t+1})^\top\mathbf q_{\mathcal I}$. Evaluating Eq.~\eqref{eq:app-cut-abc} requires one matrix-vector product $\mathbf M_{\mathcal I}^\top\mathbf r^{t+1}$ and $\mathcal O(L)$ inner products, matching the $\mathcal O(NL)$ complexity in Section~\ref{sec:complexity}.

\noindent\textit{Score-function gradient estimation.}
Let $\Delta F(\hat{\mathbf u}):=F(\mathcal B_0)-F(\mathcal B(\hat{\mathbf u}))$ denote the negative task utility gain on the development tasks. Because $\Delta F$ depends on discrete recovery and black-box LLM execution, we follow~\cite{ma2026asyndbt} and define the smooth expectation surrogate $\tilde J(\mathbf p,\mathbf z):=\mathbb E_{\mathbf b\sim P_{\mathbf p},\,\mathbf u\sim P_{\mathbf z}}[\Delta F(\hat{\mathbf u}(\mathbf b,\mathbf u))]$ under factorized Bernoulli distributions $P_{\mathbf p}(\mathbf b)=\prod_{i=1}^N \bar p_i^{b_i}(1-\bar p_i)^{1-b_i}$ and $P_{\mathbf z}(\mathbf u)=\prod_{j=1}^L \bar z_j^{u_j}(1-\bar z_j)^{1-u_j}$, where $\bar p_i,\bar z_j$ are clipped to $[\tau_0,1-\tau_0]$ ($\tau_0>0$) for numerical stability and $\hat{\mathbf u}(\mathbf b,\mathbf u)\in\mathcal V_d(\mathbf b)$. By the log-derivative identity,
\begin{equation}
\begin{aligned}
\nabla_{\mathbf p}\tilde J(\mathbf p,\mathbf z)
&= \mathbb E_{\mathbf b,\mathbf u}\bigl[\Delta F(\hat{\mathbf u})\,\nabla_{\mathbf p}\log P_{\mathbf p}(\mathbf b)\bigr], \\[2pt]
\nabla_{\mathbf z}\tilde J(\mathbf p,\mathbf z)
&= \mathbb E_{\mathbf b,\mathbf u}\bigl[\Delta F(\hat{\mathbf u})\,\nabla_{\mathbf z}\log P_{\mathbf z}(\mathbf u)\bigr].
\end{aligned}
\label{eq:app-log-deriv}
\end{equation}
Drawing $S$ Monte Carlo samples $\{(\mathbf b^{(s)},\mathbf u^{(s)})\}_{s=1}^S$ with centered feedback $\delta^{(s)}:=\Delta F(\hat{\mathbf u}^{(s)})-\bar F$ (where $\bar F$ is an unbiased baseline) and adding the analytical redundancy gradient $2\lambda_{\mathrm{red}}\mathbf K_\tau\mathbf p^t$ yields the update directions in Eq.~\eqref{eq:primal_dual_update}:
\begin{equation}
\begin{aligned}
\mathbf g_p^t ={}& \frac{1}{S}\sum_{s=1}^S \delta^{(s)}\nabla_{\mathbf p}\log P_{\mathbf p^t}(\mathbf b^{(s)}) \\
&\quad + 2\lambda_{\mathrm{red}}\mathbf K_\tau\mathbf p^t, \\[4pt]
\mathbf g_z^t ={}& \frac{1}{S}\sum_{s=1}^S \delta^{(s)}\nabla_{\mathbf z}\log P_{\mathbf z^t}(\mathbf u^{(s)}),
\end{aligned}
\label{eq:app-mc-grad}
\end{equation}
evaluated at $(\mathbf p^t,\mathbf z^t)$ and $(\mathbf p^{t+1},\mathbf z^t)$, respectively, where on $(\tau_0,1-\tau_0)$ each score entry has the closed form $[\nabla_{\mathbf p}\log P_{\mathbf p}(\mathbf b)]_i=(b_i-p_i)/(p_i(1-p_i))$ and $[\nabla_{\mathbf z}\log P_{\mathbf z}(\mathbf u)]_j=(u_j-z_j)/(z_j(1-z_j))$.

\noindent\textit{Feasible projection slices.}
The two Euclidean projection sets used in Eq.~\eqref{eq:primal_dual_update} are explicitly defined as
\begin{equation}
\begin{aligned}
\Omega_{\mathcal I}^p(\mathbf z^t)
&= \{\mathbf p\in\mathcal R_{\mathcal I}\mid \mathbf C\mathbf p\geq\mathbf H\mathbf z^t\}, \\
\Omega_{\mathcal I}^z(\mathbf p^{t+1})
&= \{\mathbf z\in[0,1]^L\mid \mathbf H\mathbf z\leq\mathbf C\mathbf p^{t+1}\} \\
&\quad \cap\{\mathbf z\in[0,1]^L\mid \mathbf G\mathbf z\leq\mathbf 1\}.
\end{aligned}
\label{eq:app-slices}
\end{equation}
Given a feasible iterate $(\mathbf p^t,\mathbf z^t)\in\Omega_{\mathcal I}$, both slices are nonempty closed convex polytopes (containing $\mathbf p^t$ and $\mathbf 0$, respectively, when $\mathbf C\geq\mathbf 0$), so each projection admits a unique solution computable via standard convex quadratic programming~\cite{bubeck2015convex}.

\section{Complexity breakdown and regional convergence guarantees}\label{app:complexity-and-convergence}

This appendix details the component-wise computational complexity supporting Section~\ref{sec:complexity} and establishes the regional objective bounds and finite-violation guarantees of Algorithm~\ref{alg:tbs} within a fixed nonempty verified region $\Omega_{\mathcal I}$.

\noindent\textit{Component-wise complexity breakdown.}
Table~\ref{tab:app-complexity} itemizes the invocation frequency and per-call cost of every operation across Algorithm~\ref{alg:tbs} and Section~\ref{sec:skill_deployment}. Scheduled cut maintenance runs every $k_{\mathrm{pre}}$ iterations during the first $T_1$ steps, executing at most $\lfloor T_1/k_{\mathrm{pre}}\rfloor\leq T_{\max}$ times; its cumulative overhead $\mathcal O(\lfloor T_1/k_{\mathrm{pre}}\rfloor(NL+A_{\max}))$ is therefore absorbed into the per-iteration verification and primal-dual update terms. Collecting the dominant iterative operations yields Eq.~\eqref{eq:overall_complexity} in Section~\ref{sec:complexity}, while Table~\ref{tab:app-complexity} additionally records the lightweight slice projections ($c_2$), the one-time discrete recovery step, and test-time skill retrieval.

\begin{table*}[t]
\centering
\small
\begin{tabular}{@{}llll@{}}
\toprule
component & reference & frequency & per-call complexity \\
\midrule
redundancy gradient $2\lambda_{\mathrm{red}}\mathbf K_\tau\mathbf p$ & Eq.~\eqref{eq:primal_dual_update} & $T_{\max}$ & $\mathcal O(N^2)$ \\
feedback gradient estimation $(\mathbf g_p^t,\mathbf g_z^t)$ & Eq.~\eqref{eq:app-mc-grad} & $T_{\max}$ & $\mathcal O(c_1(N+L))$ \\
cut aggregation \& dual update & Eq.~\eqref{eq:primal_dual_update} & $T_{\max}$ & $\mathcal O(A_{\max}(N+L))$ \\
feasible slice projections $(\Pi_{\Omega_{\mathcal I}^p},\Pi_{\Omega_{\mathcal I}^z})$ & Eq.~\eqref{eq:app-slices} & $T_{\max}$ & $\mathcal O(c_2)$ \\
cached affine response \& distance check & Eq.~\eqref{eq:affine_response} & $T_{\max}$ & $\mathcal O(NL)$ \\
active-region recomputation ($\mathbf p^{t+1}\notin\mathcal R_{\mathcal I}$) & Eq.~\eqref{eq:app-mq} & $R\ll T_{\max}$ & $\mathcal O(c_{\mathrm{qp}})$ \\
cut deletion \& new cut construction & Eqs.~\eqref{eq:new_cut},~\eqref{eq:cut_deletion} & $\lfloor T_1/k_{\mathrm{pre}}\rfloor$ & $\mathcal O(NL+A_{\max})$ \\
development task evaluation (feasible) & Alg.~\ref{alg:tbs} & $T_{\mathrm{feas}}\leq T_{\max}$ & $\mathcal O(c_{\mathrm{eval}})$ \\
final top-$m$ retention \& 0-1 ILP recovery & Eq.~\eqref{eq:edit_recovery} & $1$ & $\mathcal O(N\log N)+c_{\mathrm{ilp}}$ \\
test-time top-$k$ skill retrieval & Eq.~\eqref{eq:skill_retrieval} & per test task & $\mathcal O(|\mathcal B_{\mathrm{TBS}}|\log|\mathcal B_{\mathrm{TBS}}|)$ \\
\bottomrule
\end{tabular}
\caption{Component-wise computational complexity breakdown of TBS across cutting-plane optimization (Algorithm~\ref{alg:tbs}) and skill bank deployment (Section~\ref{sec:skill_deployment}).}
\label{tab:app-complexity}
\end{table*}

\noindent\textit{Regional objective bounds.}
Fix a nonempty verified region $\Omega_{\mathcal I}$ and assume finite task utilities. Index scheduled maintenance checks after initialization by $t\geq 1$, and denote $h_t:=h_{\mathcal I}(\mathbf w^t)$ and $g_t:=[h_t-\varepsilon]_+$. Let $v_t$ be the infimum of the upper-level objective over $\mathcal Q_{\mathcal I}^t$, $v_\varepsilon^*$ the regional infimum over $\mathcal Z_{\mathcal I}^{\mathrm{relax}}$, and $U_t$ the best actual task objective among response-feasible candidates evaluated through check $t$ (including initialization $\mathbf w^0$). Define the running lower bound $B_t:=\max_{1\leq j\leq t} v_j$ and optimality gap $G_t:=U_t-B_t$. By Eq.~\eqref{eq:app-prop1-inclusion} in Appendix~\ref{app:cutting-plane-validity}, $\mathcal Z_{\mathcal I}^{\mathrm{relax}}\subseteq\mathcal Q_{\mathcal I}^j$ holds at every check $j\geq 1$, regardless of cut deletions via Eq.~\eqref{eq:cut_deletion}. Taking infima over both sets gives $v_j\leq v_\varepsilon^*$ for all $j\leq t$, so $B_t\leq v_\varepsilon^*$. Conversely, since $U_t$ minimizes over evaluated points in $\mathcal Z_{\mathcal I}^{\mathrm{relax}}$, we have $v_\varepsilon^*\leq U_t$ and hence $G_t\geq 0$. By construction, $U_{t+1}\leq U_t$ and $B_{t+1}=\max\{B_t,v_{t+1}\}=B_t+[v_{t+1}-B_t]_+$; subtracting $G_{t+1}=U_{t+1}-B_{t+1}$ from $G_t=U_t-B_t$ yields
\begin{equation}
\begin{aligned}
& B_t \leq v_\varepsilon^* \leq U_t, \\[2pt]
& G_t - G_{t+1} = (U_t - U_{t+1}) + [v_{t+1} - B_t]_+ \geq 0.
\end{aligned}
\label{eq:app-regional-bounds}
\end{equation}
Consequently, $\{G_t\}_{t\geq 1}$ is nonincreasing and bounded below by $0$, so it converges to a nonnegative limit.

\noindent\textit{Response checks with cut deletion.}
Fix $\delta>0$ and suppose each checked iterate $\mathbf w^t\in\Omega_{\mathcal I}$ satisfies every active cut in $\mathcal A^{t-1}$ up to error $\eta\in[0,\delta)$, while every check with $g_t>0$ adds a fresh cut via Eq.~\eqref{eq:new_cut}. Let $K_T(\delta)$ count checks with $g_t>\delta$ among the first $T$ checks, and let $D_T$ count individual cut deletions through check $T$. Partition the violating checks $\{t\in\{1,\ldots,T\}\mid g_t>\delta\}$ into $\mathcal S_{\mathrm{del}}$, whose newly generated cut is later deleted on or before check $T$, and $\mathcal S_{\mathrm{surv}}$, whose cut remains in $\mathcal A^k$ for all subsequent checks $k\leq T$. Because each cut is deleted at most once, $|\mathcal S_{\mathrm{del}}|\leq D_T$.

Consider any two distinct checks $s,t\in\mathcal S_{\mathrm{surv}}$ with $s<t$. Since the cut $j_s$ generated at check $s$ survives until check $t$, we have $l_{j_s}(\mathbf w^t)\leq\eta$. Applying the exact residual identity in Eq.~\eqref{eq:app-cut-identity} with $\mathbf r^s:=\mathbf r(\mathbf w^s)$ and $\mathbf r^t:=\mathbf r(\mathbf w^t)$ gives
\begin{equation}
\frac{1}{2}\|\mathbf r^t-\mathbf r^s\|_2^2
= (h_t-\varepsilon)-l_{j_s}(\mathbf w^t)
> \delta-\eta,
\label{eq:app-packing-dist}
\end{equation}
so $\|\mathbf r^t-\mathbf r^s\|_2>\sqrt{2(\delta-\eta)}$. Because both $\mathbf z^k$ and $\mathbf z^*(\mathbf p^k)$ lie in $[0,1]^L$, every residual $\mathbf r^k=\mathbf z^k-\mathbf z^*(\mathbf p^k)$ belongs to the hypercube $[-1,1]^L$. Set $s_{\mathrm{grid}}:=\sqrt{2(\delta-\eta)/L}$ and partition each coordinate interval $[-1,1]$ into $m_{\mathrm{grid}}:=\lceil 2/s_{\mathrm{grid}}\rceil$ equal sub-intervals. The resulting axis-aligned grid comprises $m_{\mathrm{grid}}^L$ sub-cubes, each of side length $2/m_{\mathrm{grid}}\leq s_{\mathrm{grid}}$ and Euclidean diameter at most $s_{\mathrm{grid}}\sqrt{L}=\sqrt{2(\delta-\eta)}$. By Eq.~\eqref{eq:app-packing-dist}, at most one residual from $\mathcal S_{\mathrm{surv}}$ can lie in each sub-cube. Since $m_{\mathrm{grid}}$ is an integer satisfying $m_{\mathrm{grid}}\leq 1+2/s_{\mathrm{grid}}=1+\sqrt{2L/(\delta-\eta)}$, we obtain $|\mathcal S_{\mathrm{surv}}|\leq m_{\mathrm{grid}}^L\leq P_L(\delta,\eta)$, where
\begin{equation}
P_L(\delta,\eta)
:= \left\lfloor\left(1+\sqrt{\frac{2L}{\delta-\eta}}\right)^{\!L}\right\rfloor.
\label{eq:app-packing-num}
\end{equation}
Summing $|\mathcal S_{\mathrm{del}}|+|\mathcal S_{\mathrm{surv}}|$ yields the finite-violation bound
\begin{equation}
K_T(\delta) \leq D_T + P_L(\delta,\eta).
\label{eq:app-checks-bound}
\end{equation}
In particular, setting $\eta=\delta/2$, assuming $D_T\leq D_{\max}$, and defining $Q:=D_{\max}+P_L(\delta,\delta/2)+1$, the first check $\tau_\delta$ attaining $g_t\leq\delta$ satisfies $\tau_\delta\leq Q$ whenever $k_{\mathrm{pre}}Q\leq\min\{T_1,T_{\max}\}$.

\section{Discrete recovery feasibility and stability}\label{app:recovery-feasibility-stability}

This appendix establishes the feasibility, exact 0-1 linear reformulation, and perturbation stability of the discrete skill bank recovery in Section~\ref{sec:skill_deployment}.

\noindent\textit{Feasibility of discrete recovery.}
Given any continuous candidate $\mathbf w_{\mathrm{best}}=(\mathbf p,\mathbf z)$ returned by Algorithm~\ref{alg:tbs} with $\mathbf p\in\mathcal P$ and retention budget $m\in\{1,\ldots,N\}$, selecting the $m$ largest entries of $\mathbf p$ always produces a valid binary trace indicator $\hat{\mathbf b}\in\{0,1\}^N$ satisfying $\mathbf 1^\top\hat{\mathbf b}=m$. Because the evidence supply matrix $\mathbf C$ is entrywise nonnegative and $\hat{\mathbf b}\geq\mathbf 0$, we have $\mathbf C\hat{\mathbf b}\geq\mathbf 0$. Consequently, the zero edit plan $\mathbf v=\mathbf 0\in\{0,1\}^L$ always satisfies both the evidence constraint $\mathbf H\mathbf 0=\mathbf 0\leq\mathbf C\hat{\mathbf b}$ and the compatibility constraint $\mathbf G\mathbf 0=\mathbf 0\leq\mathbf 1$. Hence the discrete feasible set $\mathcal V_d(\hat{\mathbf b})$ is nonempty; since it is also a finite subset of $\{0,1\}^L$, the recovery problem in Eq.~\eqref{eq:edit_recovery} always admits at least one global minimizer.

\noindent\textit{Exact 0-1 linear reformulation and tie-breaking.}
For any binary edit vector $\mathbf v\in\{0,1\}^L$, idempotence ($v_j^2=v_j$ for every $j\in\{1,\ldots,L\}$) yields
\begin{equation}
\begin{aligned}
\|\mathbf v-\mathbf z\|_2^2
&= \sum_{j=1}^L \bigl(v_j^2 - 2z_j v_j + z_j^2\bigr) \\[2pt]
&= \|\mathbf z\|_2^2 + (\mathbf 1 - 2\mathbf z)^\top\mathbf v.
\end{aligned}
\label{eq:app-binary-id}
\end{equation}
Because $\|\mathbf z\|_2^2$ is constant with respect to $\mathbf v$, minimizing Euclidean distance $\|\mathbf v-\mathbf z\|_2^2$ over $\mathcal V_d(\hat{\mathbf b})$ is exactly equivalent to solving the 0-1 integer linear program in Eq.~\eqref{eq:edit_recovery}~\cite{vielma2015mixed}. To ensure deterministic and reproducible skill bank updates, ties in top-$m$ trace retention and among multiple minimizers of Eq.~\eqref{eq:edit_recovery} are broken by fixed lexicographic index order, making the recovery map $(\mathbf p,\mathbf z)\mapsto(\hat{\mathbf b},\hat{\mathbf u})$ single-valued.

\noindent\textit{Perturbation stability of skill bank recovery.}
Fix the trace weight vector $\mathbf p^t$ at check $t$, which fixes both $\hat{\mathbf b}$ and $\mathcal V_d(\hat{\mathbf b})$. Let $\mathbf z^*:=\mathbf z^*(\mathbf p^t)$ denote the exact lower-level optimal response, and define the linear recovery cost $J(\mathbf v;\mathbf z):=(\mathbf 1-2\mathbf z)^\top\mathbf v$. Let $\mathbf u^*\in\arg\min_{\mathbf v\in\mathcal V_d(\hat{\mathbf b})} J(\mathbf v;\mathbf z^*)$ be the exact recovered edit plan, and define its optimality margin over all distinct feasible alternatives as
\begin{equation}
d_u := \min_{\mathbf v\in\mathcal V_d(\hat{\mathbf b})\setminus\{\mathbf u^*\}}
\bigl[J(\mathbf v;\mathbf z^*)-J(\mathbf u^*;\mathbf z^*)\bigr],
\label{eq:app-edit-margin}
\end{equation}
with the convention $d_u=+\infty$ when $|\mathcal V_d(\hat{\mathbf b})|=1$. Now consider an approximate edit state $\mathbf z^t$ whose response violation satisfies $g_t=[h_t-\varepsilon]_+\leq\delta$ for some $\delta\geq 0$. Because $h_t=\frac{1}{2}\|\mathbf z^t-\mathbf z^*\|_2^2\leq\varepsilon+\delta$, we have $\|\mathbf z^t-\mathbf z^*\|_2\leq\sqrt{2(\varepsilon+\delta)}$. For any distinct feasible plan $\mathbf v\in\mathcal V_d(\hat{\mathbf b})\setminus\{\mathbf u^*\}$, expanding the cost difference around $\mathbf z^*$ gives
\begin{equation}
\begin{aligned}
& J(\mathbf v;\mathbf z^t) - J(\mathbf u^*;\mathbf z^t) \\[2pt]
&\quad = \bigl[J(\mathbf v;\mathbf z^*) - J(\mathbf u^*;\mathbf z^*)\bigr] \\[2pt]
&\qquad - 2(\mathbf z^t-\mathbf z^*)^\top(\mathbf v-\mathbf u^*).
\end{aligned}
\label{eq:app-stability-decomp}
\end{equation}
Since $\mathbf v,\mathbf u^*\in\{0,1\}^L$, every entry of $\mathbf v-\mathbf u^*$ lies in $\{-1,0,1\}$, implying $\|\mathbf v-\mathbf u^*\|_2\leq\sqrt{L}$. Applying the Cauchy--Schwarz inequality and Eq.~\eqref{eq:app-edit-margin} to Eq.~\eqref{eq:app-stability-decomp} yields
\begin{equation}
\begin{aligned}
& J(\mathbf v;\mathbf z^t) - J(\mathbf u^*;\mathbf z^t) \\[2pt]
&\quad \geq d_u - 2\|\mathbf z^t-\mathbf z^*\|_2\|\mathbf v-\mathbf u^*\|_2 \\[2pt]
&\quad \geq d_u - 2\sqrt{2L(\varepsilon+\delta)}.
\end{aligned}
\label{eq:app-stability-bound}
\end{equation}
Therefore, whenever the edit margin satisfies $d_u>2\sqrt{2L(\varepsilon+\delta)}$, Eq.~\eqref{eq:app-stability-bound} gives $J(\mathbf v;\mathbf z^t)>J(\mathbf u^*;\mathbf z^t)$ for every $\mathbf v\in\mathcal V_d(\hat{\mathbf b})\setminus\{\mathbf u^*\}$. Hence $\mathbf u^*$ is the unique minimizer of Eq.~\eqref{eq:edit_recovery} at $\mathbf z^t$, so the approximate state $\mathbf z^t$ and the exact lower-level response $\mathbf z^*(\mathbf p^t)$ recover the identical edit plan $\mathbf u^*$ and deployment skill bank $\mathcal B(\mathbf u^*)$.

\noindent\textit{Implication for relaxed optimization.}
Combining Eq.~\eqref{eq:app-stability-bound} with the finite-violation guarantee in Appendix~\ref{app:complexity-and-convergence} shows that once Algorithm~\ref{alg:tbs} reaches a check with $g_t\leq\delta$ and the exact recovery margin exceeds $2\sqrt{2L(\varepsilon+\delta)}$, neither the relaxation tolerance $\varepsilon$ nor the residual violation $\delta$ alters the recovered discrete skill bank.

\section{Detailed information for datasets}\label{app:datasets}

Our experiments span four domains---software engineering, interactive tool use, financial reasoning, and terminal execution---covering seven evaluation subsets in total. We describe each domain and its benchmark protocol below.

\noindent\textit{SWE.}
 We evaluate on \textsc{SWE-bench Verified}~\cite{jimenez2024swebench,chowdhury2024swebenchverified}, where each instance corresponds to a real GitHub issue in a target Python repository. The agent must synthesize a code patch that is applied and validated inside an isolated container environment, and task success $R_i$ is determined by passing the benchmark's repository unit tests after patch application. We evaluate on \textit{Django} (231 tasks) and \textit{SymPy} (75 tasks), the two repositories with the largest task coverage in \textsc{SWE-bench Verified}. We sample 20 tasks from each repository as the development set $\{x_i\}_{i=1}^M$ for trace collection and skill-bank optimization, and evaluate on the remaining held-out tasks (211 for Django and 55 for SymPy).

\noindent\textit{AppWorld.}
\textsc{AppWorld}~\cite{trivedi2024appworld} is an interactive autonomous agent benchmark built around a controllable suite of everyday applications and executable APIs (e.g., email, file system, and payment services). Tasks require multi-step planning, code generation, and tool invocation within a stateful sandbox, with task success $R_i$ measured by automated state-based unit tests (Task Goal Completion). We sample 30 instances from the \texttt{dev} partition (57 tasks) as the development set, and evaluate on the two official held-out test partitions: \textit{Normal} (168 tasks) and \textit{Challenge} (417 tasks), where the latter introduces harder and more compositional scenarios.

\noindent\textit{Finance.}
We evaluate domain-specific financial reasoning on \textit{FiNER}~\cite{loukas2022finer} and \textit{Formula}~\cite{wang2025finlora}, both grounded in structured eXtensible Business Reporting Language (XBRL) filings. \textit{FiNER} requires tagging numeric and textual tokens in financial disclosures with one of 139 fine-grained XBRL entity types, testing regulated financial information extraction; \textit{Formula} requires locating relevant fields in structured XBRL filings and executing multi-step numerical computations to answer financial queries. Both benchmarks measure performance via exact-match prediction accuracy. For each benchmark, we randomly sample 100 training instances and 300 validation instances from the original splits.

\noindent\textit{Terminal-Bench.}
We further evaluate command-line agent execution on \textsc{Terminal-Bench 2.0 Verified}~\cite{merrill2026terminalbench,zai2026terminalbenchverified}, a verified release of Terminal-Bench 2.0 comprising 89 containerized terminal tasks with audited Docker environments and disambiguated instructions.
 Tasks span software compilation, environment configuration, debugging, and shell scripting inside isolated containers, and performance is evaluated via automated verification scripts measuring Task Completion Rate (TCR). In our experiments, we randomly sample 20 training instances and 30 validation instances (disjoint) from the 89 tasks.

\section{Prompt templates}\label{app:prompts}

This appendix provides the exact prompt templates used across the TBS pipeline: initial skill bank construction ($\mathcal B_0$, Table~\ref{tab:prompt-init-bank}), candidate skill edit proposal ($\mathcal E$, Table~\ref{tab:prompt-edit-proposal}), and skill-augmented agent execution ($\mathcal A(x;S)$, Table~\ref{tab:prompt-execution}). The execution prompt in Table~\ref{tab:prompt-execution} is shared identically between development-set utility evaluation ($F$) and test-time deployment with $\mathcal B_{\mathrm{TBS}}$.

\begin{table*}[t]
\centering
\small
\begin{tabular}{@{}l@{}}
\toprule
\textbf{Instruction description} \\
\midrule
\begin{minipage}{0.97\textwidth}
\vspace{3pt}
You are a reflection model tasked with constructing an initial skill bank from successful and failed agent execution traces. Extract transferable operational knowledge that can guide future tasks, rather than memorizing task-specific answers.

\smallskip
Successful execution traces:\\
\{SUCCESS\_TRACES\}

\smallskip
Failed execution traces:\\
\{FAILED\_TRACES\}

\smallskip
Analyze both trace collections using the following instructions:\\
\textbf{1. Learn procedures from successful traces.} Identify useful decision rules, ordered actions, and verification steps supported by successful execution. Retain the conditions under which these procedures were effective.\\
\textbf{2. Learn boundaries and failure handling from failed traces.} Identify consequential mistakes, misleading assumptions, missing checks, and conditions under which a procedure should not be used. Convert these observations into applicability restrictions, failure-detection rules, and evidence-supported recovery actions. Do not present an untested correction as a verified procedure.\\
\textbf{3. Consolidate related knowledge.} Merge semantically equivalent lessons while preserving meaningful differences in applicability. Each skill should describe one coherent, reusable procedure.\\
\textbf{4. Ground every skill in trace evidence.} Use only the supplied traces and feedback. Exclude task-specific answers, private values, and unsupported generalizations. Preserve the identifiers of all traces supporting each skill.

\smallskip
Represent each skill using exactly five fields:\\
- \texttt{description}: A concise description $d(s)$, used for skill retrieval. State the problem addressed and the operational principle.\\
- \texttt{applicability\_conditions}: Observable conditions under which the skill applies, including relevant scope restrictions.\\
- \texttt{execution\_steps}: Ordered, actionable steps, including checks needed to verify the result.\\
- \texttt{failure\_handling}: Failure indicators, actions to avoid, and supported recovery or fallback procedures.\\
- \texttt{source\_traces}: Identifiers of the supplied traces supporting the skill.

\smallskip
Return one valid JSON object only, without explanations or Markdown fences. Use unique skill identifiers as keys:\\
\texttt{\{}\\
\hspace*{1.2em}\texttt{"skills": \{}\\
\hspace*{2.4em}\texttt{"skill\_001": \{}\\
\hspace*{3.6em}\texttt{"description": "...",}\\
\hspace*{3.6em}\texttt{"applicability\_conditions": ["..."],}\\
\hspace*{3.6em}\texttt{"execution\_steps": ["..."],}\\
\hspace*{3.6em}\texttt{"failure\_handling": ["..."],}\\
\hspace*{3.6em}\texttt{"source\_traces": ["trace\_id"]}\\
\hspace*{2.4em}\texttt{\}}\\
\hspace*{1.2em}\texttt{\}}\\
\texttt{\}}

\smallskip
Use an empty array when a list field has no supported content. If no reusable skills are supported, return \texttt{\{"skills": \{\}\}}.
\vspace{3pt}
\end{minipage} \\
\bottomrule
\end{tabular}
\caption{Prompt used by the reflection model for initial skill bank construction ($\mathcal B_0$).}
\label{tab:prompt-init-bank}
\end{table*}

\begin{table*}[t]
\centering
\small
\begin{tabular}{@{}l@{}}
\toprule
\textbf{Instruction description} \\
\midrule
\begin{minipage}{0.97\textwidth}
\vspace{3pt}
You are a reflection model tasked with proposing evidence-grounded edits to a skill bank. Generate candidate edits for subsequent optimization; do not directly modify the bank or decide which candidates will be accepted.

\smallskip
Current skill bank:\\
\{INITIAL\_SKILL\_BANK\}

\smallskip
Development execution traces and evaluation feedback:\\
\{TRACE\_FEEDBACK\}

\smallskip
Each feedback record should retain its trace identifier, relevant execution steps, observed outcomes, and available evaluation signals.

\smallskip
Compare the current skills with the supplied evidence and consider three operation types:\\
\textbf{1. add:} Propose a new skill when the traces support a reusable procedure or failure boundary that is not adequately covered by existing skills.\\
\textbf{2. delete:} Propose removing an existing skill when the evidence supports that it is incorrect, misleading, or redundant. Mere absence of use is not sufficient evidence for deletion.\\
\textbf{3. revise:} Propose revising an existing skill when its description, applicability conditions, execution steps, or failure handling are incomplete, overly broad, or contradicted by the supplied evidence.

\smallskip
Follow these requirements:\\
- Preserve successful procedures unless the evidence justifies changing them.\\
- Use failed traces to refine applicability boundaries, prevent repeated errors, and improve verification or recovery.\\
- Prefer a focused revision over adding a duplicate skill.\\
- Do not infer a skill's usefulness or harmfulness solely from the overall success or failure of a trace.\\
- Make each candidate independently interpretable, retain exact skill and trace identifiers, and do not invent evidence, outcomes, or task-specific answers.

\smallskip
Represent every candidate using exactly five fields:\\
- \texttt{operation\_type}: One of \texttt{"add"}, \texttt{"delete"}, or \texttt{"revise"}.\\
- \texttt{target\_skill}: An existing skill identifier for \texttt{delete} or \texttt{revise}; a fresh identifier for \texttt{add}.\\
- \texttt{edit\_content}: A complete five-field skill object for \texttt{add} or \texttt{revise}; \texttt{null} for \texttt{delete}. A revision must contain the full replacement skill, rather than an informal description of changes.\\
- \texttt{source\_traces}: Identifiers of traces supporting the operation.\\
- \texttt{evidence\_requirements}: Explicit evidence records specifying the trace, evidence location, and observation needed to justify the operation.

\smallskip
Return one valid JSON object only, without explanations or Markdown fences. Use unique candidate identifiers as keys:\\
\texttt{\{}\\
\hspace*{1.2em}\texttt{"edits": \{}\\
\hspace*{2.4em}\texttt{"edit\_001": \{}\\
\hspace*{3.6em}\texttt{"operation\_type": "revise", "target\_skill": "skill\_001",}\\
\hspace*{3.6em}\texttt{"edit\_content": \{}\\
\hspace*{4.8em}\texttt{"description": "...", "applicability\_conditions": ["..."],}\\
\hspace*{4.8em}\texttt{"execution\_steps": ["..."], "failure\_handling": ["..."], "source\_traces": ["trace\_id"]}\\
\hspace*{3.6em}\texttt{\},}\\
\hspace*{3.6em}\texttt{"source\_traces": ["trace\_id"],}\\
\hspace*{3.6em}\texttt{"evidence\_requirements": [\{"trace\_id": "trace\_id", "evidence\_locator": "execution step or feedback field", "required\_observation": "..."\}]}\\
\hspace*{2.4em}\texttt{\}}\\
\hspace*{1.2em}\texttt{\}}\\
\texttt{\}}

\smallskip
The example illustrates \texttt{revise}; use the same five candidate fields for \texttt{add} and \texttt{delete} according to the definitions above. Do not output optimization matrices or acceptance decisions. If no edits are justified, return \texttt{\{"edits": \{\}\}}.
\vspace{3pt}
\end{minipage} \\
\bottomrule
\end{tabular}
\caption{Prompt used by the reflection model for candidate skill edit proposal ($\mathcal E$).}
\label{tab:prompt-edit-proposal}
\end{table*}

\begin{table*}[t]
\centering
\small
\begin{tabular}{@{}l@{}}
\toprule
\textbf{Instruction description} \\
\midrule
\begin{minipage}{0.97\textwidth}
\vspace{3pt}
\textbf{[SYSTEM]}

\smallskip
\{BASE\_AGENT\_INSTRUCTIONS\}

\smallskip
Task and environment constraints:\\
\{TASK\_CONSTRAINTS\}

\smallskip
You are completing the user's task with a retrieved skill bank. Use the following skills as conditional operational guidance.

\smallskip
Retrieved skills:\\
\texttt{\textless retrieved\_skills\textgreater}\\
\{RETRIEVED\_SKILLS\}\\
\texttt{\textless /retrieved\_skills\textgreater}

\smallskip
Each retrieved skill is serialized in the following fixed order: skill identifier, \texttt{description}, \texttt{applicability\_conditions}, \texttt{execution\_steps}, \texttt{failure\_handling}, and \texttt{source\_traces}.

\smallskip
Apply the skills according to these instructions:\\
\textbf{1. Check applicability before use.} Compare each skill's applicability conditions with the current task and observed environment state. Use a skill only when the relevant conditions are satisfied.\\
\textbf{2. Follow the supported procedure.} For an applicable skill, use its execution steps to guide actions and verification. Reassess applicability when new observations change the task state.\\
\textbf{3. Respect failure boundaries.} Monitor the failure indicators and restrictions specified in \texttt{failure\_handling}. When a procedure fails, use its supported recovery steps or continue by gathering task-specific evidence.\\
\textbf{4. Resolve conflicts using current evidence.} The user's task, governing instructions, environment constraints, and directly observed evidence take precedence over retrieved guidance. Do not force a skill onto an incompatible situation.\\
\textbf{5. Avoid interference from irrelevant skills.} Ignore skills whose conditions are not satisfied. If no skill applies, solve the task using the base agent instructions and available evidence.\\
\textbf{6. Preserve the task output contract.} Use skills as procedures rather than stored answers. Source-trace identifiers are provenance metadata, not evidence about the current task. Return the answer or perform actions in the required format.

\medskip
\textbf{[USER]}

\smallskip
Task: \{TASK\_INPUT\}\\
Available context: \{TASK\_CONTEXT\}\\
Required output format: \{OUTPUT\_FORMAT\}
\vspace{3pt}
\end{minipage} \\
\bottomrule
\end{tabular}
\caption{Prompt used by the frozen language agent for skill-augmented task execution ($\mathcal A(x;S)$).}
\label{tab:prompt-execution}
\end{table*}

\end{document}